\pdfoutput=1
\documentclass[]{fairmeta}

\usepackage{amsmath,amsfonts,bm}

\def\eqref#1{equation~\ref{#1}}

\def\1{\bm{1}}

\DeclareMathAlphabet{\mathsfit}{\encodingdefault}{\sfdefault}{m}{sl}
\SetMathAlphabet{\mathsfit}{bold}{\encodingdefault}{\sfdefault}{bx}{n}

\newcommand{\ie}{\textit{i}.\textit{e}.,\xspace}
\newcommand{\eg}{\textit{e}.\textit{g}.,\xspace}
\usepackage{float}
\usepackage{graphicx}
\graphicspath{{figs/}}
\usepackage{multirow}
\usepackage[utf8]{inputenc} %
\usepackage[T1]{fontenc}    %
\usepackage{hyperref}       %
\usepackage{url}            %
\usepackage{booktabs}       %
\usepackage{amsfonts}       %
\usepackage{nicefrac}       %
\usepackage{microtype}      %
\usepackage{xcolor}         %
\definecolor{eegcolor}{HTML}{3487F4}
\definecolor{megcolor}{HTML}{2BB6A3}
\definecolor{ieegcolor}{HTML}{6E3ECE}
\definecolor{fmricolor}{HTML}{E745A3}
\definecolor{fnirscolor}{HTML}{F28135}
\definecolor{fnirsink}{HTML}{C9661F}
\usepackage{tablefootnote}
\usepackage{xspace}
\newcommand{\probeft}{AP-FT\xspace}
\newcommand{\probelora}{AP-LoRA\xspace}
\usepackage{dsfont}
\usepackage{pifont}         %
\usepackage{array}
\usepackage{longtable}    %
\newcolumntype{L}[1]{>{\raggedright\arraybackslash}p{#1}}

\usepackage{listings}
\lstdefinelanguage{yaml}{
  keywords={true,false,null,y,n},
  keywordstyle=\color{blue!70!black}\bfseries,
  sensitive=false,
  comment=[l]{\#},
  commentstyle=\color{gray}\itshape,
  stringstyle=\color{purple!70!black},
  morestring=[b]',
  morestring=[b]",
}
\lstdefinestyle{nbcode}{
  basicstyle=\scriptsize\ttfamily,
  breaklines=true,
  breakatwhitespace=true,
  columns=fullflexible,
  keepspaces=true,
  showstringspaces=false,
  xleftmargin=4pt,
  frame=none,
  upquote=true,
  literate={\$}{{\$}}1,
}
\newcommand{\figpanel}[3]{\makebox[\linewidth][l]{\sffamily\fontsize{6.5}{7.5}\selectfont\textbf{#1}\hspace{0.6em}\textbf{#2}\hspace{0.5em}\textcolor{gray}{\itshape #3}}}

\ifdefined\nbfnirs \expandafter  \fi

\newcommand{\nbfnirs}{\texttt{NeuralBench-fNIRS}\xspace}
\newcommand{\devicelistreport}{EEG, MEG, iEEG, fMRI and fNIRS\xspace} %
\newcommand{\jointdevices}{EEG, MEG, iEEG, fMRI and fNIRS\xspace} %

\newcommand{\nt}{NeuralTrain\xspace}

\newcommand{\nb}{NeuralBench\xspace} %
\newcommand{\nbu}{\texttt{NeuralBench}\xspace} %
\newcommand{\nburl}{\url{https://facebookresearch.github.io/neuroai/stable/neuralbench}\xspace}
\newcommand{\modelurl}{\url{https://github.com/facebookresearch/universal-brain}\xspace} %
\newcommand{\trainingurl}{\url{https://github.com/facebookresearch/neuroai/tree/main/neuraltrain-repo}\xspace} %
\newcommand{\benchmarkurl}{\url{https://facebookresearch.github.io/neuroai/stable/neuralbench}\xspace} %
\newcommand{\nbeeg}{\texttt{NeuralBench-EEG}\xspace}
\newcommand{\nbmeg}{\texttt{NeuralBench-MEG}\xspace}
\newcommand{\nbfmri}{\texttt{NeuralBench-fMRI}\xspace}
\newcommand{\nbieeg}{\texttt{NeuralBench-iEEG}\xspace}
\newcommand{\model}{Universal Brain Model\xspace}
\newcommand{\modelsize}[1]{\texttt{#1}}  %
\newcommand{\ntasksall}{132\xspace} %
\newcommand{\ntasksunique}{74\xspace} %
\newcommand{\ndatasetsall}{235\xspace} %
\newcommand{\nbdatasets}{99\xspace} %
\newcommand{\nbsubjects}{15.2k\xspace} %
\newcommand{\nbext}{\texttt{NeuralBench-Extended}\xspace} %
\newcommand{\nbextagreement}{Kendall $\tau$ of 0.85, 0.92, 0.73, 0.95 and 0.91 on EEG, MEG, iEEG, fMRI and fNIRS between the rankings of the foundation models and task-specific architectures under \probeft\xspace}
\newcommand{\nsubjectsall}{19.6k\xspace} %
\newcommand{\nhoursall}{24.5k\xspace} %
\newcommand{\npretrainstudies}{526\xspace}
\newcommand{\npretrainhours}{113.1k\xspace} %
\newcommand{\npretrainsubjects}{38.1k\xspace} %

\newcommand{\beginsupplement}{
    \setcounter{table}{0}
    \renewcommand{\thetable}{S\arabic{table}}%
    \setcounter{figure}{0}
    \renewcommand{\thefigure}{S\arabic{figure}}%
    \setcounter{equation}{0}
    \renewcommand{\theequation}{S\arabic{equation}}%
}

\def\jointlpfteeg{46.9\xspace}
\def\jointlpftmeg{38.5\xspace}
\def\jointlpftieeg{43.5\xspace}
\def\jointlpftfmri{52.9\xspace}
\def\jointlpftfnirs{36.1\xspace}

\title{Universal Brain Model: scaling a single architecture across recording devices}

\author[1,*]{Hubert Banville}
\author[1,*]{Stéphane d'Ascoli}
\author[1,*]{Simon Dahan}
\author[1,2,3,*]{Julien Gadonneix}
\author[4,*]{Bruno Aristimunha}
\author[1]{Yohann Benchetrit}
\author[5]{Pierre Guetschel}
\author[1]{Jérémy Rapin}
\author[1]{Marlène Careil}
\author[1,6]{Jarod Lévy}
\author[1]{Saarang Panchavati}
\author[1]{Antoine Ratouchniak}
\author[1]{Linnea Evanson}
\author[7,2]{Mingfang (Lucy) Zhang}
\author[1]{Elisa Cascardi}
\author[1]{Katelyn Begany}
\author[1]{Teon Brooks}
\author[1,7]{Josephine Raugel}
\author[1,6]{Sophia Houhamdi}
\author[7,8]{Corentin Bel}
\author[2,3]{Andrea Santos Revilla}

\author[9]{Cédric Rommel}
\author[4]{Bhargav Kowshik}
\author[10]{Juan Cobos Álvarez}
\author[11]{Cuong Trinh Manh}
\author[11]{Quoc Duc Nguyen}
\author[2]{Julie Bonnaire}
\author[2,3]{Pierre Bourdillon}
\author[8]{Christophe Pallier}
\author[6]{Thomas Moreau}
\author[4]{Arnaud Delorme}
\author[1]{Jean-Rémi King}

\renewcommand\affiliationformat[2][]{\footnotesize $^{#1}$#2}
\renewcommand\contributionformat[2][]{{\footnotesize $^{#1}$#2}}
\affiliation[1]{Brain \& AI team, Meta FAIR}
\affiliation[2]{Hospital Foundation Adolphe de Rothschild}
\affiliation[3]{Université Paris Cité}
\affiliation[4]{Swartz Center for Computational Neuroscience, University of California San Diego}
\affiliation[5]{Donders Institute for Brain, Cognition and Behaviour, Radboud University}
\affiliation[6]{MIND, Inria, CEA, Université Paris-Saclay}
\affiliation[7]{École Normale Supérieure, Université PSL, CNRS}
\affiliation[8]{Cognitive Neuroimaging Unit, NeuroSpin, CEA, INSERM, CNRS, Université Paris-Saclay}
\affiliation[9]{Reality Labs, Meta}
\affiliation[10]{Institut de Génomique Fonctionnelle, Université de Montpellier, CNRS, INSERM}
\affiliation[11]{Emotiv}
\contribution[*]{Equal contribution}

\correspondence{\href{mailto:hubertjb@meta.com,sdascoli@meta.com,sdahan@meta.com,jeanremi@meta.com}{\texttt{\{hubertjb,sdascoli,sdahan,jeanremi\}@meta.com}}}

\metadata[Model]{\modelurl}
\metadata[Benchmark]{\benchmarkurl}

\abstract{
Human brain activity can be recorded with a variety of devices to resolve, down to the millisecond and the sub-millimeter scales, the unfolding of neural processes. This technical diversity has led clinical and cognitive neuroscience to a scattered set of practices, datasets and models. 
Here, we introduce \model, the first foundation model to unify five major modalities of human brain recording: electroencephalography (EEG), magnetoencephalography (MEG), intracranial EEG (iEEG), functional MRI (fMRI), and functional near-infrared spectroscopy (fNIRS). We trained a single architecture on more than 100,000 hours of recordings from over 35,000 individuals, using both self-supervised and supervised learning.
We compare it with 60 foundation and task-specific models on \nbu, a benchmark we here extend to all five devices with \ntasksunique cognitive, physiological and clinical tasks. \model obtains the highest overall score on every device and is in the top-3 on 73\,\% of task-device pairs.
It outperforms highly specialized architectures on competitive tasks such as epileptic seizure detection or image and text decoding. Performance improves regularly with model size and pretraining compute on all five devices, demonstrating the scalability of this approach. 
We make the training code, the weights of smaller versions of \model and \nb publicly available to accelerate progress in cognitive and clinical neuroscience.

}

\makeatletter
\patchcmd{\mymaketitle}{\vskip 0.5cm}{\vskip 0.3cm}{}{\errmessage{fairmeta.cls title box changed: update this patch}}
\makeatother

\begin{document}

\maketitle
\makeatletter\global\@topnum\z@\makeatother %
\enlargethispage{\baselineskip}%

\vspace{-6pt}
\noindent\begin{minipage}{\linewidth}
    \centering
    \includegraphics[width=\linewidth]{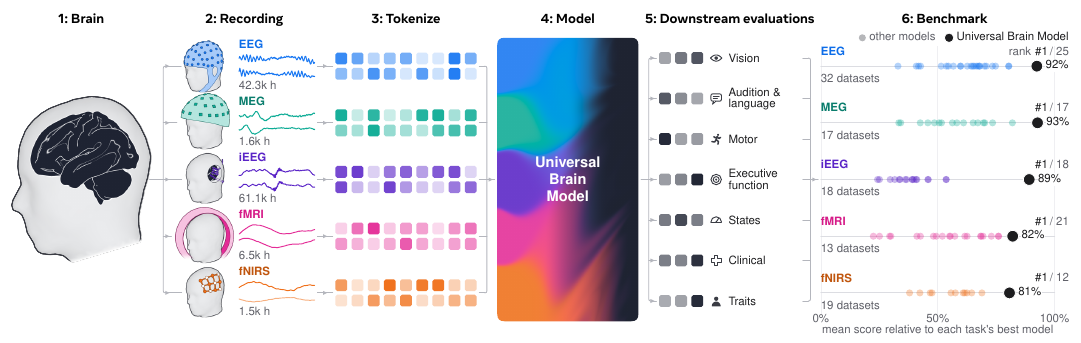}
    \captionof{figure}{\textbf{\model and \nbu.} \textbf{1--5:} one model, pretrained on \devicelistreport recordings and evaluated on the tasks of \nbu, grouped by task category. \textbf{6:} per benchmark, each model's score as a percentage of the best score on each task, averaged over tasks; \model in black with its rank.}
    \label{fig:overview}
\end{minipage}
\vspace{0pt}

\section{Introduction}

\paragraph{A variety of brain recording devices.}
The human brain is studied through a myriad of different devices to capture distinct aspects of brain activity, with temporal resolutions ranging from milliseconds (\eg MEG, EEG) to seconds (\eg fMRI) and spatial resolutions from sub-millimeters (\eg iEEG) to centimeters (fNIRS). These devices allow researchers to study perception and language, monitor physiological states and sleep stages, and identify biomarkers to diagnose, predict, and treat brain disorders.
However, this diversity has led to fragmented datasets, models, and evaluation protocols, making it difficult to transfer findings and regularities across studies.

\paragraph{Siloed models.}
Following other scientific fields, where models trained on large datasets now predict the structure of proteins~\citep{jumper2021highly} and atoms~\citep{wood2025uma}, neuroscience has begun to build data-driven models of the brain.
However, in spite of recent efforts~\citep{xiao2025brainomni,han2025diver,guo2026brainof} (reviewed by \citealp{yang2025foundation}), most models focus on a single domain or device at a time~\citep{kostas2021bendr,jiang2024labram,elouahidi2025reve, jayalath2025bbl,huang2026meggpt,jayalath2026megxl,
wang2023brainbert,
dong2024brainjepa,wang2025neurostorm,lane2026scaling,
jung2025mae,li2026geonirs,chae2026mtrenirs}.
In addition, each of these models uses a separate architecture and a fraction of the data available publicly. Consequently, data-scarce devices such as MEG and fNIRS lag behind.
Moreover, almost all models ignore the metadata associated with brain recordings (\eg stimuli, behavior, clinical states).

\paragraph{Siloed evaluation.}
Model evaluation is equally fragmented. Benchmarks typically cover a single device:
EEG benchmarks span many paradigms~\citep{banville2026neuralbench,kastrati2025eeg,xiong2025eeg,wu2025adabrain,kontras2026neuroatlas,lu2026omnieegbench,chen2026eegarena}, but those for MEG, iEEG and fMRI mostly target one dataset or application, such as speech decoding from MEG~\citep{landau2025pnpl}, movie decoding or epilepsy from iEEG~\citep{zahorodnii2025neuroprobe,chau2026imindbench,duan2026omni} and visual decoding or encoding models with fMRI~\citep{xia2024umbrae,kneeland2025nsdimagery,gifford2024algonauts}.
As a result, no benchmark evaluates a broad set of cognitive and clinical tasks across those devices, and models cannot be easily compared across devices.
In parallel, existing evaluations have not yet settled whether pretraining helps: the gains of foundation models over task-specific models or randomly initialized copies of themselves vary with the protocol and are generally small~\citep{banville2026neuralbench,kontras2026neuroatlas,chen2026eegarena,jeon2026controlled, lane2026scaling}.

\paragraph{Our approach.}
To address both challenges, we introduce \model, a single architecture trained on more than 100,000 hours of EEG, MEG, iEEG, fMRI and fNIRS recordings from more than 35,000 individuals.
To evaluate it, we extend \nbu~\citep{banville2026neuralbench} from EEG to MEG, iEEG, fMRI and fNIRS, with \ntasksunique cognitive, physiological and clinical tasks.

\begin{figure}[tp]
    \centering
    \includegraphics[width=\linewidth]{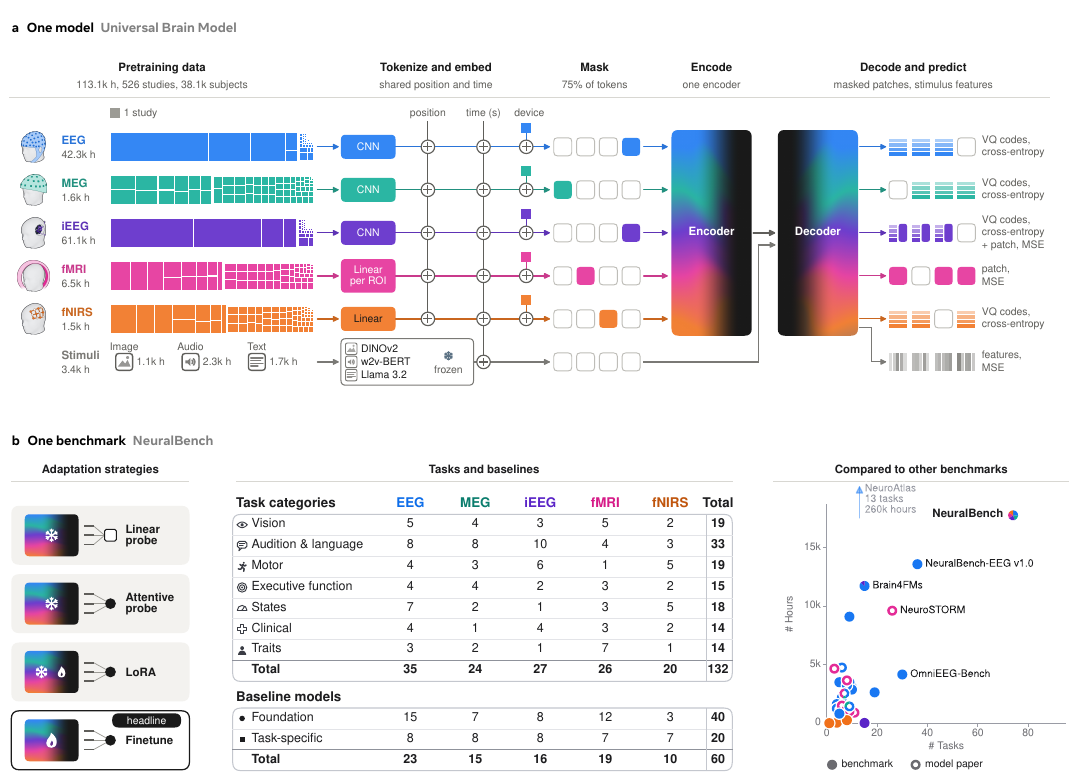}
    \caption{\textbf{\model{} and \nbu.}
    \textbf{(a)} \model is trained to predict masked brain tokens and the stimulus features extracted by frozen pretrained models (\Cref{sec:model}). 
    \textbf{(b)} \nbu. Left: the encoder is systematically adapted to each task through different probing and finetuning methods (\Cref{app:adaptation}). Middle: scored tasks and baselines per device (\Cref{app:tasks,app:baselines}). Right: tasks and evaluation hours of \nbu and of other benchmarks and model papers (\Cref{app:related}), where a task counts once across its datasets and devices and colored sectors show each device's share of the tasks.}
    \label{fig:data}
\end{figure}

\section{Methods}
\label{sec:nbu}

\paragraph{Benchmark.}
We here extend \nbu{}, originally limited to EEG~\citep{banville2026neuralbench}, to both new devices (MEG, iEEG, fMRI and fNIRS) and an extensive set of tasks. This section summarizes its protocol (see \Cref{sec:framework} for details).
Each device has its own sub-benchmark, and together they cover \ntasksunique distinct tasks (\ntasksall task-device pairs) on \nbdatasets public datasets from \nbsubjects subjects (\Cref{fig:data}b; \Cref{fig:task_catalog}).
Five further tasks on recording properties (artifacts, anatomy and another device's simultaneous recording) form a \textit{Signal} category, reported but not scored and not counted here (\Cref{app:tasks}).
Each task uses one dataset, a fixed train/validation/test split and one headline metric, averaged over three random seeds.
The \nb{} score of each device normalizes every task between a dummy predictor (0) and a perfect prediction (100), then averages, with equal weights, the tasks within each category and then the categories, so that a model can be scored without the results of any other model.
Baseline models include linear models trained with handcrafted features, task-specific architectures trained end-to-end and foundation models with public weights (\Cref{fig:data}b; \Cref{sec:framework,app:baselines}).
Foundation models are adapted with the same hyperparameters under four strategies. Two keep the encoder frozen and train a linear probe or an attentive probe~\citep{bardes2024revisiting} on its outputs (\Cref{fig:data}b). The other two first train the attentive probe alone for three epochs~\citep{kumar2022fine}, then train it together with low-rank adapters~\citep{hu2022lora} (LoRA) or with the whole encoder (full finetuning).
Unlike linear probes, attentive probes learn to weigh individual tokens, preserving information localized to specific channels or time points while accommodating variable numbers of tokens across datasets, and train only 1 to 8\,\% as many parameters as the encoder (4.2M for \model).
Finally, lightweight \textit{Lite} suites, one dataset per task category, give a quick estimate of these scores (\Cref{app:lite}).

\paragraph{Architecture.}
\model is a variant of a masked autoencoder~\citep{he2022masked} (\Cref{fig:data}a; see \Cref{sec:model} for details). 
Recording windows are cut into space-time patches, each covering one ``spatial unit'' over 0.5~s (EEG, MEG, iEEG) or 2~s (fMRI, fNIRS). The spatial unit is a channel for EEG, MEG and iEEG, a source-detector pair for fNIRS, and a cortical area~\citep{glasser2016multi} or subcortical parcel for fMRI.
A device-specific tokenizer then embeds each patch as a token, with a convolutional network (EEG, MEG, iEEG) or a linear projection (fMRI, fNIRS).
Each token is summed with a sinusoidal embedding of its timing and fixed Fourier features of its 3D position in one MNI space for all devices~\citep{fonov_unbiased_2009}, with learned embeddings of its sensor type where known (orientation and coil type for MEG, channel type and anatomical region for iEEG and fNIRS), and with a learned device embedding (\Cref{sec:model}).
In each window, 75\,\% of the brain patches of each device are masked at random, and a shared transformer encoder reads the remaining 25\,\%.
A 4-layer transformer decoder then predicts the masked brain patches. When stimuli were presented to the participants, it also predicts their features, which are always fully masked.
These features are the representations of the stimuli by Llama-3.2-3B~\citep{grattafiori2024llama3} (text), w2v-BERT~2.0~\citep{barrault2023seamless} (audio) and DINOv2-L~\citep{oquab2024dinov2} (images and video frames). They are concatenated into one token per 50~ms, with zeros for absent features, and these tokens use the same temporal embeddings as the brain tokens.
For EEG, MEG, iEEG and fNIRS, the masked patches are predicted as the discrete codes of a residual vector quantizer~\citep{zeghidour2021soundstream}, with a cross-entropy loss. The quantizer has 4 levels of 512 codes (2,048 for iEEG), and its codebooks are initialized by $k$-means on the $z$-scored patches and updated as exponential moving averages during the first 1,000 steps, then frozen.
The masked fMRI and stimulus patches are regressed with a mean squared error instead, and the iEEG patches are regressed with it in addition to the prediction of their codes.
Targets are $z$-scored per patch, and the log standard deviation of each brain patch (for fMRI, also its mean) is regressed as an auxiliary target, so that the normalization does not discard absolute scale information and slow amplitude changes (\Cref{tab:hyperparameters}).

\paragraph{Pretraining data.}
\model is pretrained on \npretrainhours hours from \npretrainstudies public iEEG (61.1k hours), EEG (42.3k~h), fMRI (6.5k~h), MEG (1.6k~h) and fNIRS studies (1.5k~h). 
Each device has one minimal preprocessing pipeline. EEG and MEG are band-pass filtered (0.1--75~Hz) and resampled to 200~Hz, iEEG filtered (0.1--200~Hz) and resampled to 500~Hz, fNIRS converted to hemoglobin concentrations, filtered (0.01--0.5~Hz) and resampled to 5~Hz, and fMRI read on the fsLR 91k grayordinates (cortical surface and subcortical voxels) at 1~Hz. Each channel is then robustly scaled and clipped. For fMRI, the BOLD time series are detrended and $z$-scored per run (see \Cref{sec:model}).

Each training example is a window of 8~s (16~s for fMRI and fNIRS) from one recording, restricted to a random subset of at most 64 sensors or contacts (128 cortical areas, subcortical parcels or source--detector pairs) and cut into at most 1,024 patches. In the downstream tasks, however, the encoder reads all the channels of each recording. 
During pre-training, windows are drawn so as to alleviate the imbalance between (i) devices (\eg iEEG vs fNIRS), (ii) studies with versus without stimuli and (iii) studies within each device. Specifically, the studies of each device form two pools, those with stimuli and those without (fNIRS has a single pool). Each pool of studies receives shares proportional to the fourth root of their hours, which roughly gives EEG 29\,\%, MEG 15\,\%, iEEG 30\,\%, fMRI 17\,\% and fNIRS 9\,\% of the windows, and raises the share of windows that overlap a stimulus to about 25\,\%. Within each pool, studies are drawn in proportion to the square root of their hours. Because each device's loss is weighted by its share of the batch's windows before the losses are summed, these shares also set the weight of each device in the objective. \model is trained with AdamW~\citep{loshchilov2017decoupled} on batches of 1,024 windows for 396,000 steps, with a warmup-stable-decay schedule~\citep{hu2024minicpm,hagele2024scaling}; hyperparameters in \Cref{tab:hyperparameters}. To prevent leakage between pretraining and evaluation, the datasets of 95 of the 132 scored task--device pairs are left out of the pretraining corpus, and, where data are scarce, only the test and validation recordings of the other 37 are held out (\Cref{sec:model}).

\begin{figure}[tp]
    \centering
    \includegraphics[width=\linewidth]{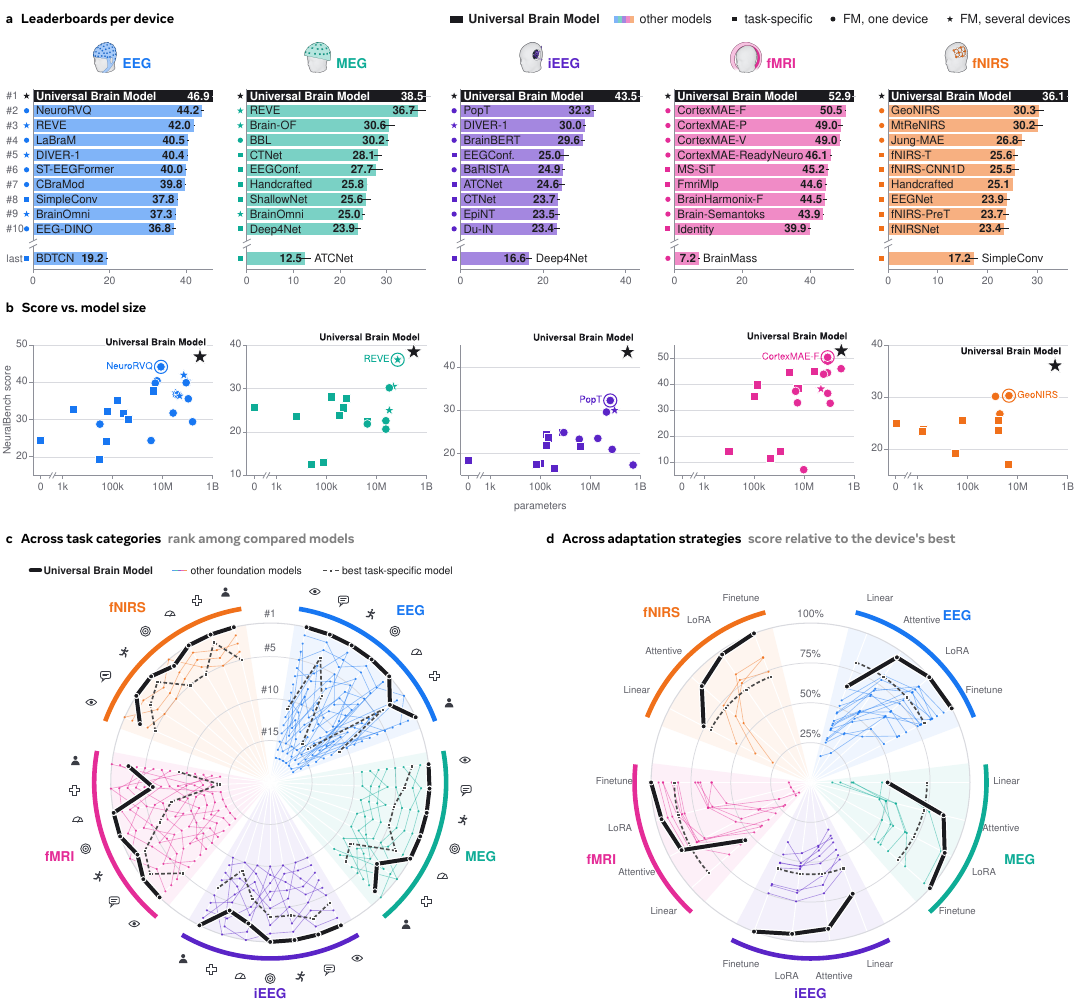}
    \caption{\textbf{Performance across devices.}
    \textbf{(a)} \nb score (full finetuning; 0=dummy, 100= perfect) of the ten best models and of the worst model per device, $\pm$ s.e.m. over three finetuning seeds.
    \textbf{(b)} \nb score against number of parameters (handcrafted features at 0); ringed: the best other foundation model of each device.
    \textbf{(c)} Rank of \model, of each other foundation model and of the device's best task-specific model (dashed) among these models, in each task category of each device, by their mean score on that category's tasks.
    \textbf{(d)} \nb score of \model and of each other foundation model per device $\times$ adaptation strategy, relative to the device's best score under any strategy (outer ring); dashed: the device's best task-specific model, trained end-to-end, shown at the same score under every strategy.}
    \label{fig:performance}
\end{figure}

\section{Results}
\label{sec:results}

\subsection{Performance across devices}
\label{sec:performance}
\label{sec:analysis}

\paragraph{Overall performance.}
On all five devices, foundation models dominate the top of the leaderboard, with \model in first place (\Cref{fig:performance}a,b). This lead extends across task categories. \model ranks first in 24 of the 35 combinations of device and task category among all the models evaluated on each device (in 25 among the models of \Cref{fig:performance}c, which leaves out handcrafted features and all but the best task-specific model).

Among all the models evaluated on each device, \model ranks first on 52 of the 86 Vision, Audition \& language, Motor and Executive-function task--device pairs (60\,\%; median rank 1), on 7 of the 18 States pairs and on 6 of the 28 Traits and Clinical pairs (21\,\%; median rank 4).
In the Clinical category, it ranks first on fNIRS and third to ninth on the other devices (third to sixth among the models of \Cref{fig:performance}c), behind NeuroRVQ~\citep{barmpas2025neurorvq} on EEG, handcrafted features on MEG (\Cref{app:baselines}), BrainBERT~\citep{wang2023brainbert} on iEEG and BNT~\citep{kan2022bnt} on fMRI.
On fMRI, the Clinical tasks remain difficult for every model once the acquisition site no longer predicts the diagnosis (\Cref{app:site_control}). Similarly, the leading model depends on the read-out protocol (\Cref{app:clinical_readout}).

\paragraph{Impact of the adaptation protocol.}
Many foundation-model papers evaluate frozen encoders with a linear probe~\citep{wang2023brainbert,wang2024eegpt,dong2024brainjepa,elouahidi2025reve,lane2026scaling}. Here, we observe that this strategy consistently underestimates what the models can do (\Cref{fig:performance}d).
Relative to full finetuning, foundation models keep 95 to 100\,\% of their score with LoRA and 70 to 90\,\% with an attentive probe on frozen features.
With a linear probe, they often keep less than half, and every foundation model falls below the best task-specific architecture on EEG, MEG and fMRI.
The linear probe also ranks the other foundation models almost independently of their ranking under full finetuning on EEG and MEG (Kendall $\tau$ of 0.10 and 0.07).
Together, these results show that a linear read-out discards much of the information that makes foundation models useful on \nbu tasks, whereas attentive probes and low-rank adaptation are cost-efficient alternatives to full finetuning.

\begin{figure}[t]
    \centering
    \includegraphics[width=\linewidth]{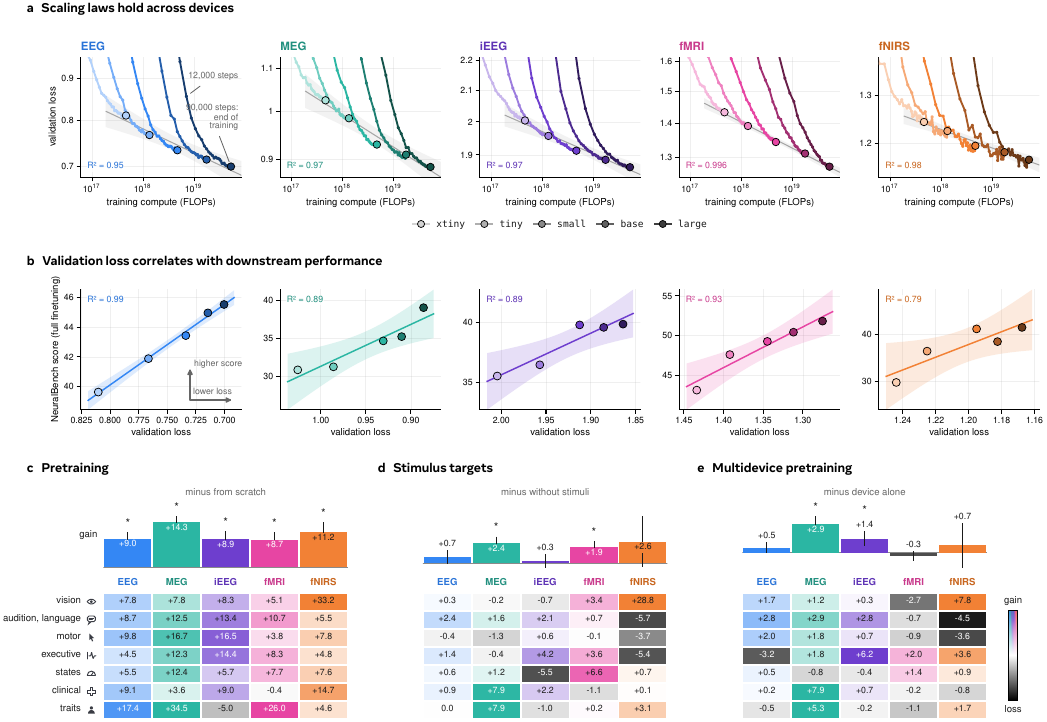}
    \caption{\textbf{Scaling and ablations of \model}, pretrained jointly on \jointdevices with the stimulus targets, from \modelsize{xtiny} to \modelsize{large}. The model compared in \Cref{sec:results} is \model{} \modelsize{large} (\Cref{sec:model}).
    \textbf{(a)} Validation loss of each device's masked tokens on held-out recordings (without the stimulus terms) against training compute; gray: a power law of compute fitted to the end-of-training losses (large dots), with its 95\,\% confidence band and its $R^2$.
    \textbf{(b)} \nb score (full finetuning) after 90,000 steps against the validation loss, with a least-squares line and its 95\,\% confidence band ($t$ distribution, 3 degrees of freedom).
    \textbf{(c--e)} Score differences per task category and device (full finetuning) between the joint \modelsize{base} model and \textbf{(c)} the same architecture trained from scratch on each task, \textbf{(d)} the same model pretrained without the stimulus targets and \textbf{(e)} the same model pretrained on the device alone (same size and steps, a fifth of the joint batch). Top: paired difference per device $\pm$ its standard error (bootstrap over tasks and seeds; *: the 95\,\% interval excludes 0).}
    \label{fig:scaling}
\end{figure}

\subsection{Scaling and ablations of \model}
\label{sec:scaling}

\paragraph{Scaling laws.}
We pretrain five sizes, from 1.6M to 308M encoder parameters, on the same number of windows, as a family of models with the same training recipe (\Cref{app:scaling_family}): one run per size, for 90,000 steps with a one-cycle schedule. On every device, the validation loss falls with training compute along each run, and each larger size ends below the smaller ones (\Cref{fig:scaling}a).
The end-of-training losses follow a power law of compute over about two orders of magnitude ($R^2$ from 0.95 on EEG to 0.996 on fMRI), without any sign of saturation at 308M parameters.
The validation loss also predicts the downstream score, which ranks the sizes in the same order as the loss on \nbeeg, \nbmeg and \nbfmri (Spearman $\rho = -1$) and nearly so on \nbieeg and \nbfnirs ($\rho = -0.9$). A line fits this relation with $R^2$ from 0.79 on \nbfnirs to 0.99 on \nbeeg (\Cref{fig:scaling}b).
The pretraining loss on held-out recordings is thus a reliable proxy for performance on \nbu's tasks, and its unsaturated decrease suggests that \model{} will keep improving with larger sizes and more compute. This clear impact of model size contrasts with the weak trend observed across competing models (\Cref{fig:performance}b).

\paragraph{Impact of pretraining.}
Trained from scratch on each task, end-to-end and with the same attentive probe, our model scores significantly below its pretrained counterpart on every device (\Cref{fig:scaling}c).
This gain is consistent across tasks. The pretrained model is better on 112 of the 132 task--device pairs (85\,\%, from 74\,\% on \nbieeg to 96\,\% on \nbmeg) and in 33 of the 35 device $\times$ task category cells.
The share of wins is highest on \nbmeg, and MEG is one of the two scarcest devices in the pretraining corpus. This result is consistent with representations learned from more than a hundred thousand hours of recordings, mostly of other devices and tasks, carrying over to data-poor settings.

\paragraph{Impact of stimulus supervision.}
Stimuli were presented in only 3\,\% of the pretraining hours (about 25\,\% of the windows drawn, as the sampler balances the studies), yet predicting their features, at the same compute, improves the score on every device, significantly on \nbmeg and \nbfmri (\Cref{fig:scaling}d).
The gain is uneven across task categories: Audition \& language, States and Clinical improve on four of the five devices, Vision, Executive function and Traits on three, and Motor, one of the categories furthest from the content of the targets (embeddings of images, speech and text), on only one. Overall, the gain appears in 22 of the 35 device $\times$ task category cells and on 77 of the 132 task--device pairs.
Pairing recordings with what participants saw, heard or read thus adds a supervision signal that masked prediction alone does not provide.

\paragraph{Impact of multidevice pretraining.}
We tested whether pretraining on all devices at once dilutes what the model learns of each device. The joint model is never significantly below models pretrained on each device alone with the same size and number of steps (and a fifth of the joint batch), and it is significantly above them on \nbmeg and \nbieeg (\Cref{fig:scaling}e).
The benefit concentrates on \nbmeg, which improves in six of its seven task categories and on 18 of its 24 tasks. MEG is one of the two scarcest devices in the corpus (1.6k hours, against 42.3k for EEG and 1.5k for fNIRS). This is consistent with MEG and EEG recording largely the same neural sources~\citep{da2013eeg}, so that MEG may borrow from the far more abundant EEG. \nbieeg improves on 19 of its 27 tasks.
\nbfmri is the only benchmark where the joint model scores lower (in five of its seven task categories), though not significantly.

\subsection{Concrete examples}
\label{sec:examples}

\begin{figure}[tp]
    \centering
    \figpanel{a}{Image retrieval}{the seen image among 100 test images, from the predicted DINOv2 image embedding}\\[1pt]
    \includegraphics[width=\linewidth]{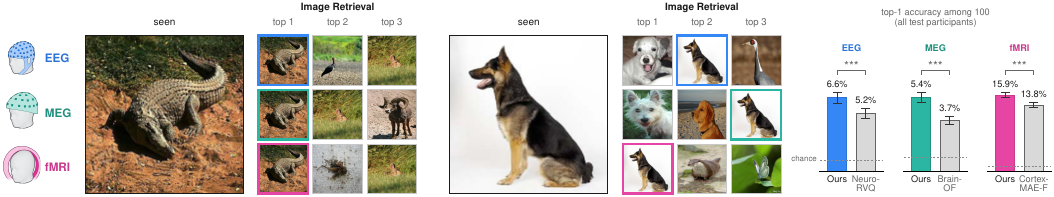}\\[12pt]
    \begin{minipage}[t]{0.5\linewidth}
        \figpanel{b}{Typing}{decoded keystroke by keystroke, test sentences}\\[1pt]
        \includegraphics[width=\linewidth]{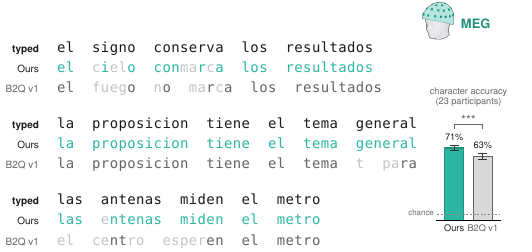}
    \end{minipage}%
    \begin{minipage}[t]{0.5\linewidth}
        \figpanel{c}{Clinical}{seizure detection over time, test patients}\\[1pt]
        \includegraphics[width=\linewidth]{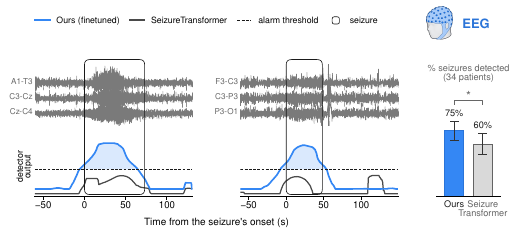}
    \end{minipage}\\[12pt]
    \begin{minipage}[t]{0.5\linewidth}
        \figpanel{d}{Sleep}{one night's hypnogram, held-out subjects}\\[1pt]
        \includegraphics[width=\linewidth]{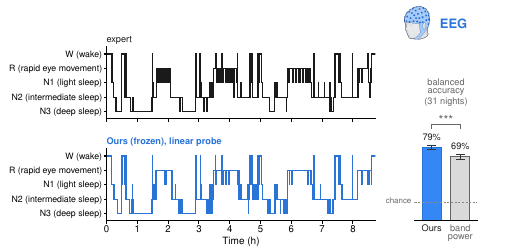}
    \end{minipage}%
    \begin{minipage}[t]{0.5\linewidth}
        \figpanel{e}{Motor}{grip force decoded over time, one test stretch}\\[1pt]
        \includegraphics[width=\linewidth]{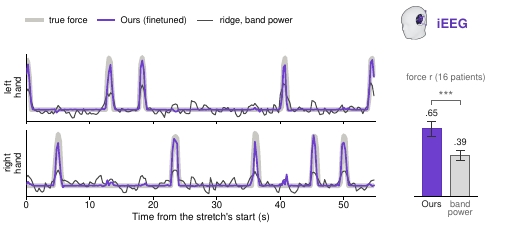}
    \end{minipage}
    \caption{\textbf{Decoding capabilities}. \textbf{(a)} NOD-EEG, NOD-MEG~\citep{zhang2025large} and NOD-fMRI~\citep{gong2023large}: two seen images and \model's three best candidates (framed: the seen image); bars: top-1 accuracy against NeuroRVQ~\citep{barmpas2025neurorvq}, Brain-OF~\citep{guo2026brainof} and CortexMAE-F~\citep{lane2026scaling}. \textbf{(b)} MEG typing~\citep{levy2025brain}: \model and Brain2Qwerty v1 (B2Q), both through a language model; matched characters in color. \textbf{(c)} Seizures in scalp EEG: outputs of \model and SeizureTransformer~\citep{wu2025seizuretransformer} minus their alarm thresholds (one false alarm per hour); bars: share of each patient's seizures detected. \textbf{(d)} Sleep stages in EEG (HMC~\citep{alvarez2022haaglanden}) from a linear probe on the frozen model, against the expert. \textbf{(e)} Grip force from ECoG~\citep{merk2022electrocorticography}, against a ridge regression on band powers.
    Examples are among the model's best, except the median night in d. Bars: 95\,\% bootstrap intervals and paired tests (McNemar in a, Wilcoxon elsewhere; *, **, ***: $p<0.05$, $0.01$, $0.001$; n.s.: not significant); the text reports two-sided sign tests for b, d and e. 
    }
    \label{fig:examples}
\end{figure}

Until now, we have compared \model with other models on a broad benchmark. Here, we turn to concrete applications and compare our model with task-specific architectures and features (\Cref{fig:examples}).
As part of the code release (\Cref{app:code}), we also provide five tutorials that show how to use \model on each device.

\paragraph{Decoding seen images.}
Many neuroscientific studies have developed special models to decode images from brain activity~\citep{horikawa2017generic,ozcelik2023brain,chen2023seeing,scotti2024mindeye2,careil2025dynadiff}.
One standard way to evaluate models is image retrieval: given a pool of images, evaluate whether a model input with brain activity can recover the true image~\citep{benchetrit2024brain,banville2025scaling,scotti2023reconstructing,song2023decoding,li2024visual}.
Here, we finetune \model to predict the DINOv2 embedding of the seen image. The model retrieves it among 100 test images from EEG, MEG and fMRI alike (\Cref{fig:examples}a). Its top-1 accuracy of 6.6, 5.4 and 15.9\,\% (1\,\% by chance) exceeds that of NeuroRVQ on EEG (5.2\,\%), Brain-OF on MEG (3.7\,\%) and CortexMAE-F on fMRI (13.8\,\%), with McNemar $p<0.001$ for all three.

\paragraph{Decoding typed sentences.}
Many brain--computer interface studies have developed special models to decode language from brain activity to rehabilitate patients who can no longer speak or move after a locked-in syndrome or an amyotrophic lateral sclerosis~\citep{moses2021neuroprosthesis,willett2023high,metzger2023high}.
Here, we finetune \model on MEG recorded while (healthy) participants type sentences on a keyboard, and compare its performance with Brain2Qwerty~\citep{levy2025brain} on a character classification task (\Cref{fig:examples}b, methods in \Cref{app:examples_methods}).
Its median character accuracy is 0.71, against 0.63 for Brain2Qwerty v1, the decoder designed for this task and introduced with this dataset, trained on the same data. Its accuracy is higher for every one of the 23 test participants (sign test, $p = 2\times10^{-7}$).

\paragraph{Decoding movements.}
Motor brain--computer interfaces let users control a cursor, a wheelchair or a prosthesis directly through intended movement~\citep{hochberg2012reach,collinger2013high,benabid2019exoskeleton}. Here, we finetune \model{} on ECoG recorded while patients grip with either hand. Our model tracks the grip force of both hands over time on later parts of the recordings (\Cref{fig:examples}e), reaching a Pearson correlation of 0.65 with the measured force (mean over three finetuning seeds).
A ridge regression on band powers, the usual features for ECoG movement decoding~\citep{merk2022electrocorticography}, reaches 0.39, underperforming our model on every one of the 16 patients (sign test, $p = 3\times10^{-5}$).

\paragraph{Detecting seizures.}
Day-long continuous EEG recordings are still largely reviewed by hand to monitor and categorize epileptic seizures.
Finetuned on a public corpus of clinical scalp EEG, \model detects the seizures of patients held out from finetuning (\Cref{fig:examples}c, methods in \Cref{app:examples_methods}).
At one false alarm per hour, it detects 75\,\% of each patient's seizures on average, against 60\,\% for SeizureTransformer, an architecture built specifically for seizure detection and winner of the 2025 Seizure Detection Challenge~\citep{wu2025seizuretransformer,dan2024szcore,dan2025quantifying}, trained on the same data (Wilcoxon over the 34 test patients with seizures: $p=0.03$).
With each detector's threshold set on the test patients themselves, it detects 76\,\% of the seizures, against 69\,\%, and on the 9 test patients absent from our pretraining corpus, 82\,\% against 46\,\% (with so few patients, neither difference is significant; $p = 0.27$ and $p = 0.08$).

\paragraph{Categorizing sleep stages.}
Sleep disorders are diagnosed from overnight recordings, thanks to manual expert scoring. Here, we applied a linear probe on the frozen \model to predict the expert's hypnogram over whole nights (\Cref{fig:examples}d, the median night), and observed a balanced accuracy of 0.79 over 31 test nights, against 0.69 for the same probe on the log band powers of the EEG.
Our model is more accurate than the band-power probe on every one of these nights (sign test, $p = 9\times10^{-10}$).
A frozen encoder with a linear read-out, trained once, could thus pre-score nights for the expert to review~\citep{perslev2021usleep,vallat2021open,thapa2026multimodal}.

\subsection{Interpretability}
\label{sec:interpretability}
\label{sec:reconstruction}

\begin{figure}[t]
    \centering
    \includegraphics[width=\linewidth]{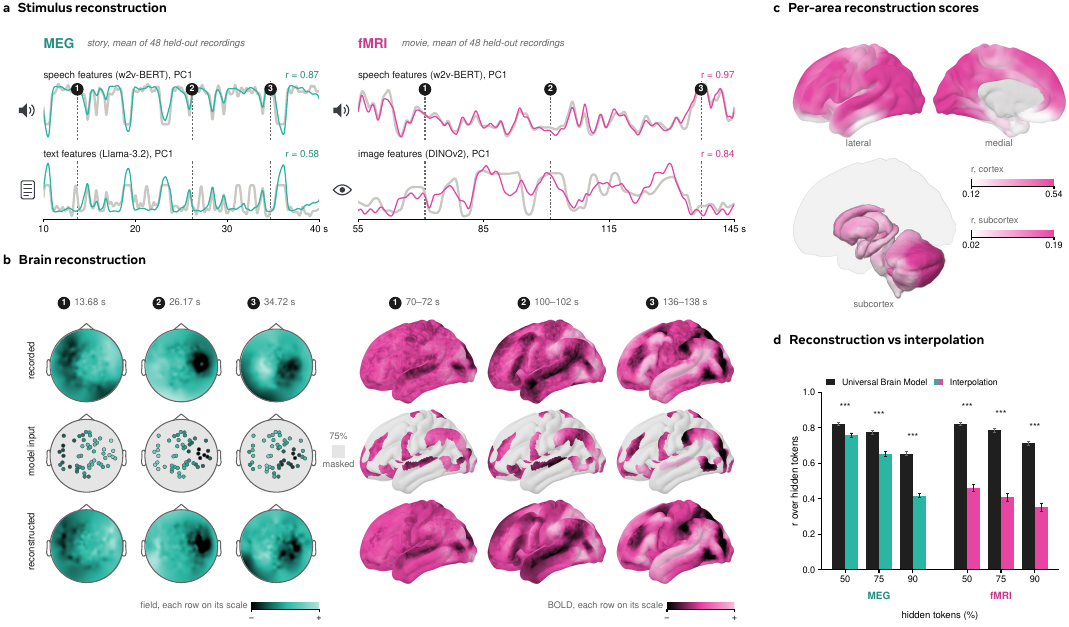}
    \caption{\textbf{Reconstruction capabilities}. \model's reconstructions from partial MEG and fMRI, without finetuning, on recordings held out of pretraining.
    \textbf{(a)} Stimulus reconstruction: stimulus features predicted from brain activity alone, projected onto the first principal component of the true features and averaged over the recordings of one stimulus. MEG: a MEG-MASC~\citep{gwilliams2023introducing} test story heard in 48 recordings; fMRI: an HCP~\citep{van2013wu} 7T movie watched by 48 test participants.
    \textbf{(b)} Brain reconstruction: at the times marked in a, the recorded maps, the model's input (25\,\% of the channels visible; light gray: masked) and the reconstruction, averaged over the 48 recordings (fMRI: 5~s later); black (negative) to light color (positive).
    \textbf{(c)} fMRI: correlation between recorded and reconstructed BOLD over the hidden tokens (75\,\% hidden at random; white to color: low to high $r$, color range: 2nd to 80th percentile of each map), on the fMRI recordings of a.
    \textbf{(d)} Correlation over the hidden tokens of \model (black) and of an interpolation of the three nearest visible channels (device color), against the share of hidden tokens; mean and 95\,\% confidence interval over the 48 held-out recordings of a; ***: $p<0.001$, Wilcoxon signed-rank test over recordings.}
    \label{fig:reconstruction}
\end{figure}

\paragraph{Reconstructing stimulus embeddings and masked brain activity.}
\model can predict, from brain activity alone, the features of the stimuli presented to the participant. We compare these predictions with the true features along their first principal component (\Cref{fig:reconstruction}a).
On MEG, averaged over the 48 recordings of a story held out of pretraining, its predicted speech features follow those of the story at $r = 0.87$.
On fMRI, averaged over 48 held-out participants watching a movie, its predicted image and speech features follow those of the movie at $r = 0.84$ and 0.97.
At three marked times, the maps reconstructed with 75\,\% of the channels hidden, averaged over the same recordings, follow the recorded ones, at spatial $r = 0.85$ to 0.89 on MEG and 0.70 to 0.92 on fMRI (\Cref{fig:reconstruction}b).
On fMRI, in the same held-out recordings, the hidden BOLD signal is reconstructed best in visual cortex, from V3 and V4 to the lateral occipital and intraparietal areas ($r$ up to 0.72), and worst in orbitofrontal cortex, the medial temporal lobe and the subcortex ($r$ 0.03 to 0.17; \Cref{fig:reconstruction}c), where the signal-to-noise ratio of fMRI is lowest.
A natural question is how our model's reconstruction compares with simple interpolation: we provide a direct unmasking comparison in \Cref{fig:reconstruction}d, 
which shows that interpolation of the three nearest visible channels underperforms significantly (48 of 48 recordings on each device; Wilcoxon $p < 10^{-8}$ in each of the six comparisons). On MEG, its advantage grows as more channels are hidden and interpolation has fewer neighbors to draw on.

\begin{figure}[tp]
    \centering
    \includegraphics[width=\linewidth]{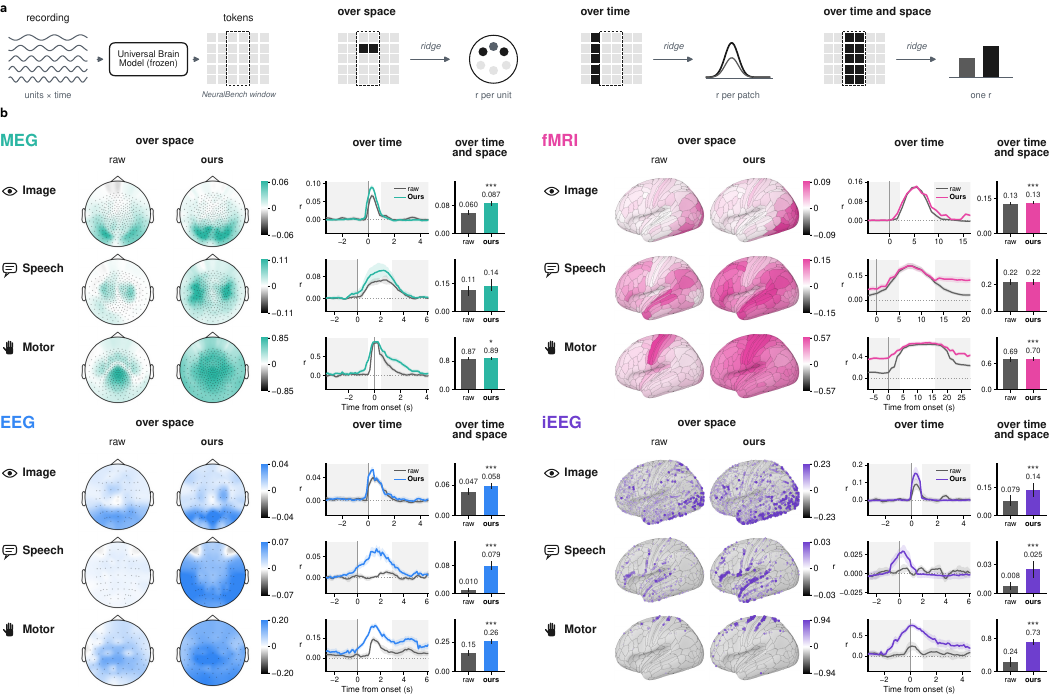}
    \caption{\textbf{Spatio-temporal structure.} Spatial and temporal decoding with the frozen \model and with the raw recordings.
    \textbf{(a)} Ridge regressions on the raw recording or on \model's tokens, over space (one per spatial unit), over time (one per time patch) and over time and space, trained and tested on the \nb split of the task.
    \textbf{(b)} Three tasks per device: Pearson $r$ over space (spatial units: MEG sensors, EEG channels, iEEG contacts, fMRI cortical areas; right-hemisphere contacts mirrored), over time (95\,\% bootstrap interval over test runs; the \nb window unshaded) and over time and space (*, **, ***: above the raw recording at $p<0.05$, $0.01$, $0.001$, paired bootstrap over test runs).}
    \label{fig:interpretability}
\end{figure}

\paragraph{Spatio-temporal structure.}
To what extent do the tokens processed by \model maintain the spatio-temporal structure of the input signal? To address this question, we fit ridge regressions on its frozen tokens to decode three tasks per device, from each spatial unit, from each time patch and from all of them at once, and compare them with the same regressions on the raw recording (\Cref{fig:interpretability}a). 
The resulting scores generally follow the same spatial organization as when the ridge is applied to the raw recording (median rank correlation between the two maps: 0.69), with image tasks best read out from occipital and ventral temporal areas in each device, speech tasks from temporal areas and motor tasks from central areas. Similarly, the decoding time courses of the tokens follow those of the raw recording (median correlation: 0.93), peaking after the event onset. 
This shows that, although attention lets every token draw on all spatial units and times of the window, the tokens maintain some of the spatial and temporal organization of the information in the recording.
However, on some tasks, such as fMRI \texttt{motor execution}, the tokens spread the information both in space (the task can be read out almost uniformly across the cortex) and in time (decoding remains above chance before and after the window of interest).
Read over every spatial unit and time at once, the tokens decode the task significantly better than the raw recording on 10 of the 12 tasks and on par on the other two (\Cref{fig:interpretability}b).
The gaps are larger for the fast devices (EEG, MEG and in particular iEEG) than for fMRI, because the tokens encode the power of fast oscillations, such as the high-gamma activity accompanying movements, whereas a linear read-out of the raw voltage only captures activity phase-locked to the event (\Cref{fig:oscillatory_power}). A ridge on the band powers of the raw recording, however, still decodes the task worse than the tokens.

\section{Discussion}
\label{sec:limitations}
In this study, we introduce \model, a single architecture unifying human brain recordings across EEG, MEG, iEEG, fMRI and fNIRS. Trained on more than 100,000 hours of recordings from more than 35,000 individuals, it ranks first on \nbu. Extended here to \ntasksunique unique tasks, \nbu is now the most extensive benchmark for clinical and cognitive recordings of brain activity. Our model obtains the highest overall score on each device, ahead of the 60 models evaluated on them (\Cref{fig:performance}), and reaches the top 3 on 73\,\% of the \ntasksall task--device pairs (\Cref{app:per_task}). A single model can thus efficiently learn neural representations across tasks and recording devices.

\paragraph{Scaling laws.}
Across existing models, size is only a weak predictor of downstream performance (\Cref{fig:performance}b). By contrast, our validation loss follows a typical scaling law, decreasing as a power law of training compute on each of the five devices, with each larger model reaching a lower loss (\Cref{fig:scaling}a; \citealp{kaplan2020scaling}). Critically, this loss reliably predicts downstream scores on \nbu (\Cref{fig:scaling}b). These findings echo a pattern repeatedly observed across machine learning, in which unifying large, heterogeneous datasets with a transformer and a self-supervised objective yields performance that scales predictably with data and compute~\citep{hestness2017deep,kaplan2020scaling,henighan2020scaling,hoffmann2024training,oquab2024dinov2,antonello2024scaling}. This scaling suggests that brain models could keep improving as the amount of publicly available brain imaging data continues to increase. Our ablations also show that learning to predict the representations of additional experimental conditions (such as the images or movies participants watched or the sounds they heard) improves the score on every device, significantly on MEG and fMRI (\Cref{fig:scaling}d). Collecting highly annotated datasets will thus be particularly valuable for improving future models~\citep{hebart2023things,stlaurent2025cneuromod,bellec2024mario,zada2025podcast}.

\paragraph{Limitations of the model.}
\model is trained only on public human recordings, so it does not yet include neural data from animal research. For the same reason, it lacks cellular-resolution devices that are rare or unavailable in humans, such as calcium imaging and single-neuron spiking. These measurements are currently handled by separate models trained on such data \citep{azabou2023unified,wang2025foundation,ye2023neural,ye2025generalist,azabou2025multisession,zhang2024universal,zhang2025neural,willeke2026omnimouse}, and it will thus be important to integrate them in the future. Finally, future work should incorporate additional measurements, such as anatomical MRI, electrocardiograms or clinical scores, to further improve this approach. Both our NeuralSet~\citep{king2026neuralset} framework and our architecture are already built to accommodate such extensions.

\paragraph{Limitations of the benchmark.}
While \nbu now spans far more devices and task categories than previous benchmarks, it remains far from complete. A wide variety of downstream tasks remains absent, in particular subject-level clinical diagnoses, for which it can be challenging to curate high-quality tasks. Models often perform close to chance level, and the small test splits prevent a reliable ranking, which calls for evaluation on larger cohorts. Many domains of cognitive science are likewise unevenly covered, with brain--computer interfaces~\citep{moses2021neuroprosthesis,willett2023high,metzger2023high,lorach2023walking} over-represented and memory barely sampled. The fNIRS and MEG evaluation tracks also remain modest, as fewer public datasets are available for these devices than for others. \nbu is designed to grow with new tasks and datasets, which can progressively fill these gaps. In the future, blind, privately held test sets will also be vital to limit overfitting to the benchmark~\citep{aristimunha2025eeg}. 

\paragraph{Fundamental and clinical applications.}
Our unified model provides cognitive neuroscience, a historically fragmented field, with a shared and practical tool to build upon. Our results show that a single backbone can outperform the state of the art in highly specialized subfields, including our own models such as Brain2Qwerty for decoding typed sentences from MEG recordings (\Cref{fig:examples}b).
These gains extend to clinical recordings. While performance on individual traits and subject-level clinical diagnoses remains modest (\Cref{fig:performance}c), our model detects epileptic seizures better than the state-of-the-art SeizureTransformer~\citep{wu2025seizuretransformer}, trained on the same data (\Cref{fig:examples}c). Highly specialized models, such as Brain2Qwerty or SeizureTransformer, bring innovative approaches that could in turn be reused on top of the features our model extracts, which is what we do with Brain2Qwerty's decoding head for typed sentences (\Cref{fig:examples}b). Although these clinical evaluations remain retrospective, the model's lead when training labels are scarce (\Cref{fig:robustness}) suggests that small clinical cohorts could benefit from pretraining on large public datasets~\citep{delorme2022nemar,Ghassemi:2018,Dan:2023,lopez2015automated,kahana2024penn,peterson2022ajile12,poldrack2016phenome}.

\paragraph{Open source.}
Translating these advances into everyday research and clinical practice depends on accessible tools. We release \nb and the \model code as open-source software, alongside pretrained weights of four model sizes, \modelsize{xtiny} to \modelsize{base}, under a non-commercial license. We hope that these releases, by uniting methods, datasets and practices, will give the field a common ground to model, compare and integrate human brain recordings and will advance both fundamental neuroscience and its clinical applications.

\FloatBarrier %
\subsubsection*{Acknowledgments}
We thank the participants of the studies on which this work rests, the neuroscience community at large for collecting and openly sharing their recordings, and the maintainers and contributors of the open-source packages on which \nb and \model are built, among them MNE-Python~\citep{Gramfort:2013}, Nilearn~\citep{abraham2014machine}, scikit-learn~\citep{pedregosa2011scikit}, pandas~\citep{mckinney2010data}, NumPy~\citep{harris2020array}, SciPy~\citep{virtanen2020scipy}, Matplotlib~\citep{hunter2007matplotlib}, PyTorch~\citep{paszke2019pytorch}, PyTorch Lightning~\citep{falcon2019pytorchligthning}, Hugging Face Transformers~\citep{wolf2020transformers}, braindecode~\citep{braindecode2026}, NeuralSet~\citep{king2026neuralset} and Exca~\citep{exca}. We also thank Meta's FAIR infrastructure team, and the legal and privacy teams who reviewed the datasets and this release.
A.D., B.K. and B.A. were supported by the National Institutes of Health (R01NS047293 and, through the BRAIN Initiative, R24MH120037) and by the National Science Foundation (awards 2423943 and 2616946).

\subsubsection*{Data acknowledgments}
We are grateful to the data-sharing platforms through which the recordings of this work are distributed, foremost OpenNeuro~\citep{markiewicz2021openneuro} and NEMAR~\citep{delorme2022nemar} (\Cref{app:licenses} lists them all).
Data were provided in part by the Human Connectome Project, WU-Minn Consortium (Principal Investigators: David Van Essen and Kamil Ugurbil; 1U54MH091657) funded by the 16 NIH Institutes and Centers that support the NIH Blueprint for Neuroscience Research; and by the McDonnell Center for Systems Neuroscience at Washington University~\citep{vanessen2021human}.
Data were provided in part by the Donders Institute for Brain, Cognition and Behaviour~\citep{schoffelen2019subject}.
For the Houston Intracranial Landmark Identification Dataset~\citep{woolnough2022dataset}: data used to perform this analysis were collected with support from the National Institutes of Health under award numbers DC014589 and NS098981 and were accessed from the Data Archive for the BRAIN Initiative with support from the National Institutes of Health under Award Number R24MH114796.
Collection of the NSD dataset was supported by NSF IIS-1822683 and NSF IIS-1822929~\citep{allen2022massive}.
The TUH EEG corpora were provided by the Neural Engineering Data Consortium of Temple University.
Data used in preparation of this article were obtained from the Alzheimer's Disease Neuroimaging Initiative (ADNI) database (adni.loni.usc.edu)~\citep{jack2008alzheimer}. As such, the investigators within the ADNI contributed to the design and implementation of ADNI and/or provided data but did not participate in the analysis or writing of this report. A complete listing of ADNI investigators can be found at \url{http://adni.loni.usc.edu/wp-content/uploads/how_to_apply/ADNI_Acknowledgement_List.pdf}.
Data collection and sharing for the Alzheimer's Disease Neuroimaging Initiative (ADNI) is funded by the National Institute on Aging (National Institutes of Health Grant U19AG024904). The grantee organization is the Northern California Institute for Research and Education. In the past, ADNI has also received funding from the National Institute of Biomedical Imaging and Bioengineering, the Canadian Institutes of Health Research, and private sector contributions through the Foundation for the National Institutes of Health (FNIH) including generous contributions from the following: AbbVie, Alzheimer's Association; Alzheimer's Drug Discovery Foundation; Araclon Biotech; BioClinica, Inc.; Biogen; Bristol-Myers Squibb Company; CereSpir, Inc.; Cogstate; Eisai Inc.; Elan Pharmaceuticals, Inc.; Eli Lilly and Company; EuroImmun; F. Hoffmann-La Roche Ltd and its affiliated company Genentech, Inc.; Fujirebio; GE Healthcare; IXICO Ltd.; Janssen Alzheimer Immunotherapy Research \& Development, LLC.; Johnson \& Johnson Pharmaceutical Research \& Development LLC.; Lumosity; Lundbeck; Merck \& Co., Inc.; Meso Scale Diagnostics, LLC.; NeuroRx Research; Neurotrack Technologies; Novartis Pharmaceuticals Corporation; Pfizer Inc.; Piramal Imaging; Servier; Takeda Pharmaceutical Company; and Transition Therapeutics.

\bibliographystyle{assets/plainnat}
\bibliography{main,datasets}

\clearpage
\newpage
\beginappendix
\beginsupplement

\def\robweightmin{1.4}
\def\robweightmax{14.3}
\def\robbelowdummyieeg{10}
\def\robfmrilowshare{-1}
\def\robeegtop{Vision, with 5 of the 35 tasks, carries 32\,\%}
\def\robgaps{4 of the 9 pairs of adjacent models on \nbeeg, 7 of 9 on \nbmeg, 6 of 9 on \nbieeg, 9 of 9 on \nbfmri and 5 of 9 on \nbfnirs}
\def\robbtwoaseen{the primary datasets of 15 of the 35 tasks of \nbeeg, 17 of the 24 of \nbmeg, 1 of the 27 of \nbieeg, 3 of the 26 of \nbfmri and 1 of the 20 of \nbfnirs}
\def\robbtwoalite{first on the 7 \nbeeg \textit{Lite} datasets (first on the whole benchmark); first on the 7 \nbmeg ones (first on the whole benchmark); first on the 7 \nbieeg ones (first on the whole benchmark) and first on the 7 \nbfmri ones (first on the whole benchmark)}
\def\roblitesuites{Category & EEG (23 ref.) & MEG (15 ref.) & iEEG (16 ref.) & fMRI (19 ref.) \\ \midrule
Vision & \texttt{video} (99\,\%) & \texttt{image} (88\,\%) & \texttt{n170} (97\,\%) & \texttt{image} (80\,\%) \\
Audition \& language & \texttt{typing} (52\,\%) & \texttt{mismatch negativity} (60\,\%) & \texttt{syllable} (66\,\%) & \texttt{word} (58\,\%) \\
Motor & \texttt{reaction time} (100\,\%) & \texttt{reaction time} (54\,\%) & \texttt{pose} (90\,\%) & \texttt{motor execution} (100\,\%) \\
Executive function & \texttt{p3} (96\,\%) & \texttt{feedback valence} (55\,\%) & \texttt{attention direction} (28\,\%) & \texttt{risk feedback} (77\,\%) \\
States & \texttt{emotion} (89\,\%) & \texttt{mental imagery} (100\,\%) & \texttt{sleep stage} (100\,\%) & \texttt{emotion} (27\,\%) \\
Clinical & \texttt{clinical event} (100\,\%) & \texttt{depression diagnosis} (100\,\%) & \texttt{clinical event} (62\,\%) & \texttt{dementia diagnosis} (96\,\%) \\
Traits & \texttt{age} (60\,\%) & \texttt{age} (98\,\%) & \texttt{age} (100\,\%) & \texttt{age group} (28\,\%) \\}

\section{Supplementary Methods}
\label{app:methods}

\subsection{\nb: design and protocol}
\label{sec:framework}
\label{app:protocol}

\subsubsection{Tasks and datasets}
\label{app:tasks}

Each evaluation in \nb is a \textit{task}. A task is defined by a configuration file that fixes its dataset, data split, preprocessing, prediction target, loss and metrics, so that every model is evaluated on it in the same way. The tasks of each device form that device's benchmark, \eg \nbeeg or \nbfmri.

\begin{figure}[!htb]%
    \centering
    \includegraphics[width=\linewidth]{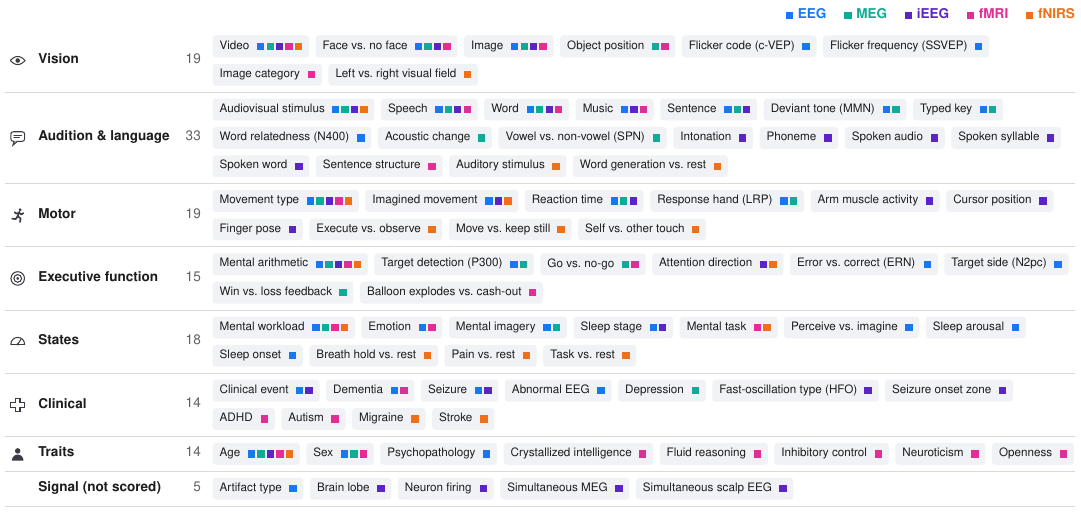}
    \caption{\textbf{Tasks of \nbu.} The \ntasksunique distinct tasks of \nbu (\ntasksall task--device pairs) by task category: one chip per task, named as in \nb (a task on several devices counts once, as do tasks of one name, \eg \texttt{n170} and \texttt{face perception}), with a square per device that has it; left, the category's tasks summed over devices. The last row, marked as not scored, shows the five \textit{Signal} tasks, which are neither scored nor counted among the \ntasksunique.}
    \label{fig:task_catalog}
\end{figure}

Tasks are organized into seven categories according to the type of information they decode from brain activity (\Cref{fig:task_catalog}).
The same categories are used on every device, and each device's \nb score gives them equal weight (\Cref{app:score}).
\textit{Vision} and \textit{Audition \& language} cover what is seen or heard, including language that is read, heard, spoken or typed (\eg retrieving the image seen or the words heard among the test stimuli).
\textit{Motor} covers movement, whether executed, imagined or observed, and its preparation.
\textit{Executive function} covers attention, inhibition, error and feedback monitoring, memory and executive tests.
\textit{States} describe the condition the participant is in, such as workload, the mental task under way, imagery, affect, pain, breathing or sleep.
\textit{Clinical} covers epileptic events and diagnoses, and \textit{Traits} the stable properties of the participant, such as age.
A further \textit{Signal} category gathers tasks on artifacts, anatomy and the simultaneous recording of another device (\eg MEG, or neuronal firing on iEEG), which are reported but not scored, and not counted in the numbers of tasks, datasets, participants and hours of \nbu. These tasks are more experimental and are not classic experiments used in the neuroscience literature.

Throughout this paper, each device-specific benchmark of \nbu evaluates every task on a single dataset, the task's ``primary dataset'': \ntasksall task--device pairs on \nbdatasets datasets.
Two other corpora use the same tasks.
\nbext includes more than one dataset per task, yielding 136 more datasets than \nbu (65 on EEG, 7 on MEG, 48 on iEEG, 8 on fMRI and 8 on fNIRS), for \ndatasetsall datasets from \nsubjectsall participants (each counted once per dataset) and \nhoursall hours of recordings.
It tests whether the primary datasets of \nbu were well chosen. On every dataset of their tasks, the rankings of the models change little (\nbextagreement).
The \textit{Lite} suites keep one primary dataset per task category, seven per device and none for fNIRS, to screen models quickly during development (\Cref{app:lite}).

\subsubsection{Task selection}
\label{app:selection}
As in the first release of \nb~\citep{banville2026neuralbench}, tasks are chosen to cover the categories of each device with public datasets.
We prioritize datasets that download without a manual access step, and tasks far from saturation, such as the decoding of images, speech or videos.
A task enters a device benchmark only once it is validated.
Control analyses, run without brain data or on windows that hold no response to the labeled event, check that its labels cannot be read from the acquisition (\eg a group recorded at another time or site), from the time of a window in its run (a fixed order of the conditions), from movements, or from stimuli shared by the training and test sets.

A task that fails these controls is fixed when possible, with windows that exclude the confounding event, a split that holds out what gives the label away, or a dataset left out (\Cref{app:protocol_limitations}).
Otherwise, it stays out of the benchmark as an unvalidated configuration, neither scored nor counted.
This is the case of \texttt{depression diagnosis} on EEG, as no public dataset we tried is free of a group confound.
On fMRI, this is also the case of the five block-design tasks of HCP-YA.
Every participant's runs follow the same block schedule, so the position of a window in its run alone, without brain data, predicts the label at 94 to 100\,\% balanced accuracy (\Cref{app:fmri}).

Reliability across seeds is also required. A task, or a dataset of a task, is included only if its scores rank the models consistently across finetuning seeds.
For each dataset of each task, we measure the reliability of the models' mean \probeft scores by the intraclass correlation~\citep{shrout1979intraclass}:
\begin{equation}
    \mathrm{ICC}(1,k) = \frac{\mathrm{MS}_\mathrm{between} - \mathrm{MS}_\mathrm{within}}{\mathrm{MS}_\mathrm{between}},
\end{equation}
where $\mathrm{MS}_\mathrm{between}$ is the mean square between the $n$ models and $\mathrm{MS}_\mathrm{within}$ the mean square within a model across its $k$ seeds (\model included, the dummy and chance predictors left out).
A task is included when its primary dataset reaches 0.75, the lower bound of good reliability~\citep{koo2016guideline}, and each of its other datasets when it does too.

\subsubsection{\textit{Lite} suites}
\label{app:lite}
Evaluating a model on a whole benchmark requires many training runs, large downloads and substantial compute. A \textit{Lite} suite gives a quick estimate instead, for evaluations repeated many times: large grids such as the degradation sweeps of \Cref{sec:robustness}, or checkpoints evaluated during pretraining. It needs only a few datasets, and its score is designed to track the scores of \nbu and \nbext (\Cref{app:lite_validation}).
In each task category of the score, a \textit{Lite} suite keeps the dataset whose normalized scores stay closest to the category's score across the reference models, the foundation models and task-specific architectures of the benchmark; \model is left out, so that the suite does not favor it.
Candidates are the primary datasets of the validated tasks that every reference model completed and whose median training run takes under an hour, so that a \textit{Lite} suite runs only datasets of \nbu.

Concretely, let $s_{mj}$ be the normalized score of reference model $m$ on candidate dataset $j$, averaged over its three seeds and clipped to $[0, 1]$, and let $S_{mc}$ be the model's score in the category $c$ of $j$, over every dataset of that category in \nbext (on fMRI, in \nbu), computed as in the \nb score (datasets averaged per task, then tasks averaged per category).
In each category, the suite takes the candidate $j$ that minimizes $\mathrm{Var}_m(s_{mj} - S_{mc})$, the variance over the reference models, and a tie goes to the candidate whose scores correlate best with $S_{mc}$ across the reference models.
A model's \textit{Lite} score is then computed like its \nb score on the seven selected datasets, as the mean over the seven categories of its normalized score, clipped to $[0, 1]$, on the dataset selected for each.
To measure how stable the choice is, we repeat the selection on 200 bootstrap resamples of the reference models of the release results, and \Cref{tab:lite_suites} gives in parentheses how often each shipped dataset is selected.

A suite is reselected only with a new version of its benchmark,
and \Cref{app:lite_validation} validates the suites on the release results.
Each holds seven datasets and costs 2 to 23\,\% of the training time of the datasets it was selected against, and the models released after its selection, starting with \model, test it out of sample.
\nbfnirs has no \textit{Lite} suite: its whole benchmark trains in 11~min per model and seed, less than any other device's \textit{Lite} suite (42 to 118~min).

\begin{table}[t]
    \centering
    \scriptsize
    \setlength{\tabcolsep}{3pt}
    \begin{tabular}{@{}>{\raggedright\arraybackslash}p{0.11\linewidth}*{4}{>{\raggedright\arraybackslash}p{0.2\linewidth}}@{}}
        \toprule
        \roblitesuites
        \bottomrule
    \end{tabular}
    \caption{\textbf{\textit{Lite} suites} of \nbu: in each category of the score, the task of each device's suite (\nbfnirs has none), and, in parentheses, how often bootstrap resamples of the reference models of the release results (ref.: their number) select its dataset (\texttt{python -m neuralbench.lite}). Versions: \texttt{NeuralBench-EEG-Lite} v2.0, and v1.0 on MEG, iEEG and fMRI.}
    \label{tab:lite_suites}
\end{table}

\subsubsection{Splitting strategy}
\label{app:splitting}
Each dataset has a single training, validation and test partition, fixed by its configuration. Each model is trained on it with three seeds. The seeds change the initialization and the dropout of the model, while the data order and the split stay the same.
As in the first release of \nb~\citep{banville2026neuralbench}, the split therefore follows what the task decodes. 
\begin{itemize}
    \item \textit{Predefined splits.} When the dataset's authors define a test set, we use it, \eg the evaluation sets of the TUH Abnormal and Events corpora (EEG \texttt{pathology} and \texttt{clinical event}) and the test videos or story of video and speech datasets (EEG and fMRI \texttt{video}, fMRI \texttt{speech} and \texttt{word}).
    \item \textit{Held-out stimuli.} Most stimulus decoding tasks test on stimuli never seen in training (images, videos, sentences, story segments, a musical composition, or the sessions in which they were heard), so that a model must decode new stimuli rather than recognize ones it has seen during training. The same participants are then in every set, since decoding new participants is often near chance~\citep{banville2026neuralbench}. When no stimulus is shown to more than one participant (the NOD images of the EEG, MEG and fMRI \texttt{image} tasks), a participant-level split also holds out the stimuli.
    \item \textit{Held-out participants.} Tasks that decode the participant, their state or their behavior rather than a stimulus (diagnoses, traits, states, movements and responses) test on participants unseen in training (about 20\,\% of them, and as many for validation), as do stimulus classification tasks with a few classes shared by every participant (\eg \texttt{object position}). These splits are stratified by diagnosis on clinical tasks and, on fMRI, keep whole families of HCP-YA on one side.
    \item \textit{Within-participant splits.} When there are few participants in a dataset, or sensor layouts differ across participants (\eg the contacts of iEEG patients), the test set holds out runs, blocks or sessions, or the last part of each recording. Half of the iEEG tasks are split this way.
    \item \textit{Preventing leaks.} A split also holds out what would give the label away. In EEG \texttt{emotion}, where every participant saw the same films, the test participants are evaluated on films held out from training. On the fMRI Clinical tasks, where the acquisition site alone, without brain data, predicts the diagnosis almost as well as the best models, \texttt{adhd diagnosis} balances its classes within each site and \texttt{dementia diagnosis} tests on ADNI centers unseen in training (\Cref{app:site_control}). The IBC tasks are split so that the order of the trials does not reveal the label (\Cref{app:fmri}).
\end{itemize}
The validation set is drawn from the training data with the same rule as the test set and selects the checkpoint by early stopping. The \nb task configuration files define the split for each task. 

\subsubsection{Performance metrics}
\label{app:metrics}
As in the first release of \nb~\citep{banville2026neuralbench}, each task has a single headline metric, set by its type, to simplify reporting:
\begin{itemize}
    \item single-label classification (cross-entropy): balanced accuracy, \ie the recall averaged over classes;
    \item multilabel classification (binary cross-entropy; EEG \texttt{artifact} and \texttt{clinical event}): the macro-averaged F1 score;
    \item regression (mean squared error): Pearson's correlation between predicted and true targets;
    \item retrieval (CLIP loss~\citep{radford2021learning}): the retrieval AUC (\Cref{eq:retrieval_auc}), which replaces the top-5 accuracy of the first release.
\end{itemize}
In a retrieval task, the model predicts from each test window the features of the stimulus presented (its target, \eg the embedding of the image seen).
Each of the $M$ stimuli of the test set is represented by one target, the mean of the targets of its windows.
For each test window $i$, we sort these $M$ candidates by the cosine similarity of their target with the window's prediction, and let $r_i$ be the position of the true stimulus in this list (1 when it is the most similar).
The retrieval AUC is the fraction of the other $M-1$ candidates ranked below the true stimulus (the area under the ROC curve of this ranking), averaged over the $N$ test windows,
\begin{equation}
\label{eq:retrieval_auc}
    \mathrm{AUC} = \frac{1}{N} \sum_{i=1}^{N} \left(1 - \frac{r_i - 1}{M - 1}\right),
\end{equation}
which is 1 when the true stimulus always ranks first and 0.5 at chance, whatever the size of the test set.

Two kinds of tasks are scored on units longer than a window.
Labels that belong to a participant (diagnoses and traits) are scored once per recording, from the majority vote or the mean of the predictions of its windows (EEG \texttt{dementia diagnosis}, \texttt{pathology} and \texttt{sex}, MEG \texttt{depression diagnosis} and \texttt{sex}, and every Clinical and Traits task of fMRI).
For the retrieval tasks \texttt{word} and \texttt{sentence} (EEG, MEG, iEEG), \texttt{produced word} (iEEG) and \texttt{video} (fNIRS), the predictions of each stimulus are averaged over its windows before retrieval, so that each stimulus counts once, however many windows it spans. This typically limits the overrepresentation of function words, and a constant prediction then scores exactly 0.5.

One task departs from these types.
EEG \texttt{sleep onset} is scored by the mean absolute error of the predicted time to sleep onset within bins of that time, averaged over the bins (0~s for a perfect model).

\subsubsection{The \nb score}
\label{app:score}
The score $s$ of a model on a dataset, averaged over its three seeds, is normalized between the score of the dummy predictor, $s_{\text{dummy}}$ (\Cref{app:baselines}), and the best achievable score of the metric, $s_{\text{perfect}}$,
\begin{equation}
\label{eq:normalized_score}
    \tilde{s} = \mathrm{clip}\left(\frac{s - s_{\text{dummy}}}{s_{\text{perfect}} - s_{\text{dummy}}},\, 0,\, 1\right),
\end{equation}
so that 0 corresponds to the dummy predictor and 100, on the $\times 100$ scale we report, to a perfect model.
In \nbext, on a task with several datasets, the clip applies to the mean of their normalized scores.
Since no score can exceed a perfect one, the clip acts only below the dummy predictor.
A model that falls below the dummy on a task, as 5\,\% of the model--task scores do in our runs, scores 0 there, so that one failed task lowers its category no more than a dummy predictor would.

The score of a device benchmark then averages the normalized scores over the datasets of each task (for \nbext only), over the tasks of each category and over the categories, so that categories with many tasks do not dominate.
\textit{Signal} tasks are excluded (\Cref{app:tasks}).
The weight of a task therefore depends on the size of its category, from \robweightmin\,\% to \robweightmax\,\% of a device score, and \Cref{app:aggregation} compares this aggregation with five alternatives.
Like a GLUE or VTAB score~\citep{wang2019glue,zhai2019vtab}, the \nb score summarizes one benchmark rather than combining separate benchmarks.
Scores of different device benchmarks, or of suite versions with different tasks, are not comparable.
The score is absolute, in that it does not depend on the other models evaluated.

\subsubsection{Adaptation strategies}
\label{app:adaptation}
Each pretrained encoder is evaluated with four adaptation strategies, a \textit{linear probe} or an \textit{attentive probe} on its frozen features, \textit{\probelora} and \textit{\probeft}, which differ in the probe that reads its outputs and in how much of the encoder is finetuned.
The linear probe reads the mean of the output tokens of the frozen encoder, the protocol of many foundation-model papers (\Cref{sec:analysis}).
The attentive probe~\citep{bardes2024revisiting} reads the output tokens of the frozen encoder with a learned query that attends to all of them, followed by a linear layer.
\probelora and \probeft use the same attentive probe.
In \probelora, the probe is first trained alone for 3 epochs, then together with low-rank adapters~\citep{hu2022lora}, placed on the layers that each model's authors adapt, and otherwise on the attention projections (\Cref{app:lora_targets}).
\probeft follows the LP-FT schedule of \citet{kumar2022fine}, with the attentive probe in place of a linear one.
The probe is first trained alone for 3 epochs, then with the whole encoder.
\probeft is the headline strategy, with the same hyperparameters for every model, up to the few settings kept from the original papers (\Cref{app:baselines}).

The linear and attentive probes are trained with a learning rate of $5\times10^{-4}$ and no weight decay.
\probelora and \probeft follow a two-phase schedule.
The learning rate warms up and decays (cosine) during the 3 probe epochs, peaking at $5\times10^{-4}$, then restarts when the adapters or the encoder are released, peaking at $5\times10^{-4}$ for \probelora (no weight decay) and at $10^{-4}$ for \probeft (AdamW, weight decay 0.05).
Training lasts up to 40 epochs, with early stopping on the validation loss (patience 10).
Low-rank adapters have rank 8, scaling factor $\alpha=16$ and dropout 0.1.
\Cref{fig:performance}d compares the foundation models' scores under these strategies (\Cref{sec:analysis}).

\FloatBarrier

\subsubsection{fMRI-specific choices}
\label{app:fmri}
fMRI data come in many flavors, depending on how far the acquired signal is preprocessed, from minimal preprocessing to motion regression, denoising and temporal filtering, and on how it is represented in space, as the voxels of a volume, averaged over the regions of a template parcellation, or projected onto the cortical sheet.
Each fMRI foundation model is pretrained on one of these flavors, with its own preprocessing, sampling rate and window length.
\nbfmri therefore preserves, as far as possible, the choices of each model's paper, and each model reads the data in the space of its pretraining, as its authors prepared it (except stated otherwise).
\nbfmri also controls two confounds of fMRI tasks, the timing of a run, which can give a label away (\Cref{app:task_selection,app:fmri_design}), and the acquisition site, which can give a diagnosis away (\Cref{app:site_control}).

\paragraph{Input spaces and preprocessing.}
\label{app:fmri_spaces}
Each dataset is read from its preprocessed derivatives (fMRIPrep 23.2 to 25.2~\citep{esteban2019fmriprep} and the HCP pipelines for HCP-YA~\citep{van2013wu,glasser2013minimal}).
Each model reads them in the space of its pretraining, MNI152NLin6Asym volumes (SwiFT, NeuroSTORM, Omni-fMRI, CortexMAE-V and CortexMAE-ReadyNeuro), parcellations of these volumes (Connectome, BNT, BrainNetCNN, BrainMass and Brain-OF), the fsaverage5 cortical surface (FmriLinear, FmriMlp, Identity, SiT and MS-SiT), parcellations of the fsLR 91k grayordinates (Brain-JEPA, Brain-Semantoks, BrainHarmonix-F and CortexMAE-P), or the grayordinates themselves (CortexMAE-F, as a flat map of the cortex, and \model).
Every recording is resampled to 1~Hz. SwiFT, NeuroSTORM, Omni-fMRI and Brain-JEPA read each voxel or parcel detrended and $z$-scored over its run, in place of their authors' normalization (to avoid a large drop in performance across many tasks).
The configuration of each model in the released code (\Cref{app:code}) gives its space and preprocessing.

\paragraph{Excluded tasks.}
\label{app:task_selection}
In some tasks, the timing of a run gives the label away: the blocks or trials follow a fixed schedule, so that a model can predict the label from when a window occurs rather than from brain activity (\Cref{app:selection}).
This is the case for the block-design tasks of HCP-YA~\citep{van2013wu}, on which linear and MLP probes reach 85 to 94\,\% on windows that end before any response to the block, and most models reach 95\,\% or more.
These tasks are nonetheless among the most reported evaluations of fMRI foundation models, none of which controls for the block schedule~\citep{wang2025neurostorm,wang2026omni,lane2026scaling,thomas2022self}.
It is also the case for some event-design tasks of IBC~\citep{pinho2018individual}, whose trials follow only a few fixed orders.
Such tasks are therefore left out of \nbfmri, or split so that timing cannot predict the label (\Cref{app:fmri_design}).

\paragraph{Task design and splits.}
\label{app:fmri_design}
Following this diagnosis, the tasks whose trials or blocks follow fixed orders are split so that the timing of a run no longer predicts the label, and each split is run both ways.
For \texttt{mental arithmetic}, \texttt{mental workload}, \texttt{emotion} and \texttt{face perception} on IBC~\citep{pinho2018individual} and for \texttt{motor execution}, models train on one half of each run's trials and test on the other, so that the test trials come at positions of the run never seen in training, which brings timing alone to chance.
\texttt{Object position} trains on one rotation direction of the wedge and tests on the other, which brings timing alone down to 25\,\% (chance: 12.5\,\%).
The Multi-Domain Task Battery~\citep{king2019functional} keeps a small cue, as its 32 run orders are shared by all participants (timing alone 12.9\,\%, chance: 3.8\,\%).
On windows that end before any response to the labeled event, which only timing can inform, the other event tasks stay within 5 points of chance, except \texttt{cognitive state} (8.5 points above chance).
Event tasks read the response 2 to 4~s after the event, stimulus tasks 2 to 5~s after the stimulus, and the tasks labeled per participant tile each run into windows of 5 to 21~s.

\paragraph{Site-only control on the Clinical tasks.}
\label{app:site_control}
The three Clinical tasks pool acquisition sites whose proportions of patients differ (7 sites in ADHD-200~\citep{brown2012adhd200}, 24 in ABIDE~I~\citep{dimartino2014autism} and 57 centers in ADNI).
When every site appears in both the training and the test set, as in the foundation-model papers that report these datasets~\citep{lane2026scaling,dong2025brainharmony,dong2024brainjepa,yang2024brainmass,wang2026omni,wang2025neurostorm,guo2026brainof,gijsen2026brainsemantoks,kan2022bnt}, a classifier given only the site reaches 55.4\,\% on \texttt{adhd diagnosis} and 46.1\,\% on \texttt{dementia diagnosis} (chance: 50.0 and 33.3\,\%), close to the best models (\Cref{tab:site_control}).
The splits of \nbfmri remove this shortcut, as \texttt{adhd diagnosis} balances its classes within each site and \texttt{dementia diagnosis} tests on unseen centers, which brings the site-only classifier to chance (\Cref{app:splitting}).
\texttt{asd diagnosis} keeps a split by participant, as the site alone already predicts little there (51.0\,\%).

\begin{table}[h]
\centering
\small
\caption{Site-only control on the fMRI Clinical tasks: balanced accuracy (\%) on the test sets. Site only: the class proportions of each site in the training set, without brain data, on a split by participant with every site in training and test, and on the split of \nbfmri. Best model and \model at \probeft, scored per recording, mean over seeds.}
\label{tab:site_control}
\resizebox{\linewidth}{!}{%
\begin{tabular}{lcccccc}
\toprule
Task (dataset) & Sites (train / test) & Chance & Site only, participant split & Site only, \nbfmri split & Best model & \model \\
\midrule
\texttt{adhd diagnosis} (ADHD-200) & 7 / 7 & 50.0 & 55.4 & 50.0 & 60.7 (CortexMAE-P) & 54.0 \\
\texttt{dementia diagnosis} (ADNI) & 36 / 10 & 33.3 & 46.1 & 33.3 & 46.5 (BNT) & 42.3 \\
\texttt{asd diagnosis} (ABIDE~I) & 24 / 24 & 50.0 & 51.0 & 51.0 & 61.9 (BNT) & 54.8 \\
\bottomrule
\end{tabular}}
\end{table}

\subsubsection{Computational considerations}
\label{app:compute}
\begin{figure}[t]
    \centering
    \includegraphics[width=\linewidth]{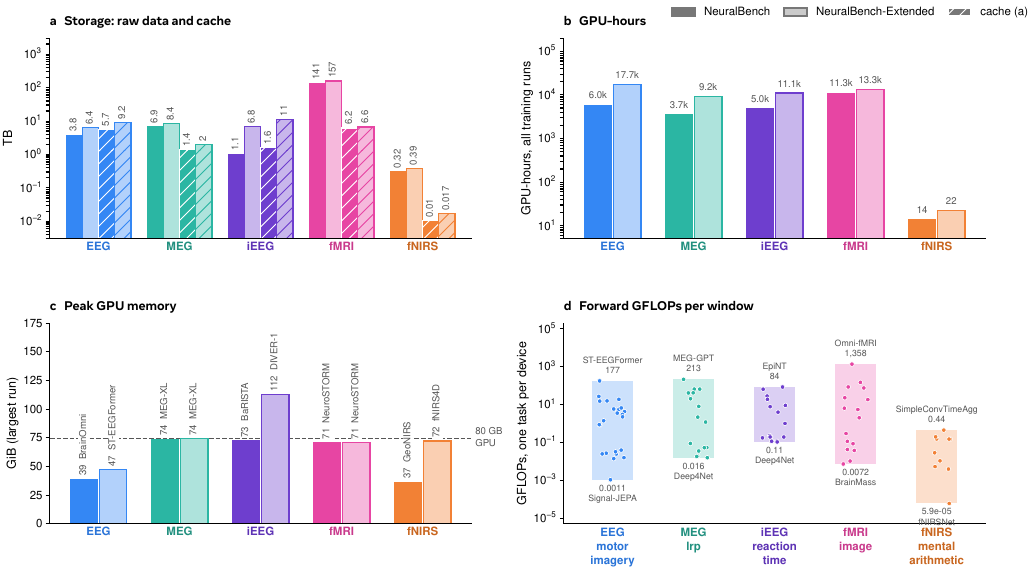}
    \caption{\textbf{Computational requirements of \nb} per device benchmark, for \nbu and \nbext. \textbf{(a)} Raw data and preprocessing cache on disk. \textbf{(b)} GPU-hours of the baselines' training runs (\Cref{tab:baselines}; three seeds; foundation models with the four adaptation strategies). \textbf{(c)} Peak GPU memory of the largest run, and its model. \textbf{(d)} Forward GFLOPs per window of every task-specific and foundation model on one task per device. fMRI: \nbu only. The extra datasets of \nbfmri ran \probeft only.}
    \label{fig:compute}
\end{figure}

\Cref{fig:compute} gives the storage and compute that each device benchmark takes with the baselines of \Cref{tab:baselines}, measured on the runs of this work.
By default, each training run requests one GPU, 10 CPU cores and 64~GB of memory, and trains for at most 40 epochs (\Cref{app:adaptation}).
GPU-hours count the training and validation epochs of each run times the GPUs it requests, and a foundation model counts its four adaptation strategies, or \probeft alone on the extra datasets of \nbfmri.
Preprocessing, testing and the baselines fitted once (the dummy predictor and the handcrafted pipelines of EEG, MEG, iEEG and fNIRS) are not counted.
On disk (\Cref{fig:compute}a), the raw data are the dataset folders as downloaded, with their preprocessed derivatives (several fMRIPrep output spaces for fMRI).
The cache holds what \nb computes from them and stores for later runs, namely each model's preprocessed recordings and the targets of the tasks.

\subsubsection{Code availability}
\label{app:code}
\nb is open source under the MIT license, at \url{https://github.com/facebookresearch/neuroai}, and documented at \nburl, with a page per task and per model.
\texttt{pip install neuralbench} (Python 3.12 or newer) installs four packages: \texttt{neuralbench} (task and model configurations, command-line interface, scores and leaderboards), \texttt{neuralset} (from recordings and events to batches of brain signals and stimulus features), \texttt{neuralfetch} (downloads from the original sources, as no data are redistributed) and \texttt{neuraltrain} (models, losses and metrics).
The command line downloads the data (\texttt{-{}-download}) and runs a task, a device benchmark (\texttt{neuralbench <device> all}), \nbext (\texttt{extended}) or a \textit{Lite} suite (\texttt{lite}), on SLURM or locally, for any registered model (\eg \texttt{-m universal\_brain\_<device>}) with the four adaptation strategies of this work (\texttt{-w main}).
A new model, given as a YAML configuration or a PyTorch module (\texttt{evaluate\_model}), is scored against the published runs with the splits and dummy floors shipped with each release, and a new task is added with a YAML configuration.
The code of \model, with the configuration of every run of this work, is released under the MIT license at \modelurl, and its pretraining code is part of \nt, at \trainingurl.
Its weights, in four sizes trained on the datasets cleared for release, are released under the CC BY-NC 4.0 license at \url{https://huggingface.co/facebook/universal-brain-xtiny} and its \texttt{-tiny}, \texttt{-small} and \texttt{-base} counterparts.

\paragraph{Versions.}
\label{app:versions}
Each suite of \nb is versioned, and a result names its adaptation strategy, its number of seeds, and its suite and version, \eg \nbeeg~v2.0 or \texttt{NeuralBench-EEG-Lite}~v2.0.
This work uses \nbeeg~v2.0, which succeeds the first release, \nbeeg~v1.0~\citep{banville2026neuralbench}, and the first version, v1.0, of \nbmeg, \nbieeg, \nbfmri and \nbfnirs. Each \nbext variant has the version of its benchmark, and the \textit{Lite} suites have their own, v2.0 on EEG and v1.0 on MEG, iEEG and fMRI.
A minor version adds to a suite and a major version changes it, and \nb scores are compared within one version (\Cref{app:score}). A \textit{Lite} suite is reselected, with a new version, when its benchmark changes, not when models are added.

\paragraph{Changes since \nbeeg~v1.0.}
\label{app:v1_changes}
\nbeeg~v2.0 is a major version, so its scores cannot be compared with those of v1.0~\citep{banville2026neuralbench}. \Cref{tab:v1_changes} lists what changed. The splitting principle (\Cref{app:splitting}) and the preprocessing of task-specific architectures and foundation models (\Cref{app:baselines}) are unchanged.

\begin{table}[htbp]
\centering
\scriptsize
\setlength{\tabcolsep}{3pt}
\begin{tabular}{@{}>{\raggedright\arraybackslash}p{0.17\linewidth}>{\raggedright\arraybackslash}p{0.36\linewidth}>{\raggedright\arraybackslash}p{0.43\linewidth}@{}}
\toprule
 & \nbeeg~v1.0 & This work (\nbeeg~v2.0 + \texttt{NeuralBench-MEG/iEEG/fMRI/fNIRS}~v1.0) \\
\midrule
Devices & EEG (preliminary MEG and fMRI examples) & EEG, MEG, iEEG, fMRI and fNIRS \\
EEG tasks & 36 & 35 scored: depression, Parkinson's disease and schizophrenia diagnosis removed; \texttt{music}, \texttt{perception imagination} and \texttt{sleep onset} added; \texttt{artifact} in the Signal category, not scored \\
Primary datasets & -- & new for \texttt{age}, \texttt{sex}, \texttt{image}, \texttt{motor imagery}, \texttt{p3} and \texttt{video} (\Cref{fig:task_catalog}) \\
Variants & \textit{Core}, \textit{Full} & \nbu, \nbext and the \textit{Lite} suites (\Cref{app:lite}) \\
Task categories & 8: cognitive decoding, BCI, evoked responses, clinical, internal state, sleep, phenotyping, miscellaneous & 7 scored (Vision, Audition \& language, Motor, Executive function, States, Clinical, Traits) and Signal, not scored (\Cref{app:tasks}) \\
Aggregate & mean per-task rank & \nb score: each task normalized between a dummy predictor and a perfect score, categories weighted equally (\Cref{app:score}) \\
Retrieval metric & top-5 accuracy & retrieval AUC (\Cref{app:metrics}) \\
Adaptation of foundation models & full finetuning, linear head on mean-pooled tokens & four strategies; headline: \probeft (\Cref{app:adaptation}) \\
EEG foundation models & 6 & \Cref{tab:baselines} \\
\bottomrule
\end{tabular}
\caption{Changes from \nbeeg~v1.0~\citep{banville2026neuralbench} to the benchmarks of this work: \nbeeg~v2.0 and the first version, v1.0, of \nbmeg, \nbieeg, \nbfmri and \nbfnirs.}
\label{tab:v1_changes}
\end{table}

\FloatBarrier

\FloatBarrier

\subsection{Baseline models}
\label{app:baselines}
\label{app:baseline_table}
\Cref{tab:baselines} lists the models that each device benchmark evaluates, in four groups.
The reference predictors are the dummy predictor, which sets the 0 of the score, and the chance predictor.
Handcrafted features are read by a linear model, and task-specific architectures are trained from scratch on each task.
Foundation models with public weights are adapted with the strategies of \Cref{app:adaptation}.
The paragraphs below describe them, with their preprocessing and weights.

{\scriptsize
\renewcommand{\arraystretch}{0.92}
\setlength{\tabcolsep}{3pt}
\setlength{\LTcapwidth}{\textwidth}
\begin{longtable}{L{2.7cm} l L{2.5cm} L{3.05cm} L{4.85cm}}
\caption{\textbf{Baselines of \nbu}: type, devices on which each model is evaluated (all: every device benchmark), reference and pretrained weights. Reference predictors: the dummy predictor (most frequent class, label prevalence or mean target of the training set), the 0 of the score, and the chance predictor, the device's default architecture left at its random initialization. Handcrafted: features read by logistic or ridge regression (on fMRI, by a linear probe), one pipeline per task; octants: the contacts averaged within each of eight brain octants. Task-specific: trained from scratch on each task. Foundation models: public weights, from the Hugging Face Hub repository or the authors' release (Weights), adapted with the strategies of \Cref{app:adaptation}; REVE runs twice on MEG, with each sensor at its own position and with each sensor snapped to the nearest electrode of its position bank, and MEG-XL with both released checkpoints.}
\label{tab:baselines}\\
\toprule
Model & Type & Devices & Reference & Weights \\
\midrule
\endfirsthead
\multicolumn{5}{l}{\Cref{tab:baselines}, continued}\\
\toprule
Model & Type & Devices & Reference & Weights \\
\midrule
\endhead
\bottomrule
\endlastfoot
Dummy & Reference & all & -- &  \\
Chance & Reference & all & -- &  \\
\midrule
xDAWN, tangent space & Handcrafted & EEG, MEG & \citet{rivet2009xdawn} &  \\
Tangent space & Handcrafted & EEG, MEG, fNIRS & \citet{barachant2011multiclass} &  \\
Log co-spectra & Handcrafted & EEG & \citet{Kalunga_2016} &  \\
Octant waveforms or spectrograms & Handcrafted & iEEG & -- &  \\
Connectome & Handcrafted & fMRI & -- &  \\
Channel mean and slope & Handcrafted & fNIRS & -- &  \\
\midrule
ShallowFBCSPNet & Task-specific & EEG, MEG, iEEG & \citet{schirrmeister2017deep} &  \\
Deep4Net & Task-specific & EEG, MEG, iEEG & \citet{schirrmeister2017deep} &  \\
EEGNet & Task-specific & EEG, MEG, iEEG, fNIRS & \citet{lawhern2018eegnet} &  \\
BDTCN & Task-specific & EEG, MEG, iEEG & \citet{gemein2020bdtcn} &  \\
EEGConformer & Task-specific & EEG, MEG, iEEG & \citet{song2022eegconformer} &  \\
ATCNet & Task-specific & EEG, MEG, iEEG & \citet{altaheri2022atcnet} &  \\
CTNet & Task-specific & EEG, MEG, iEEG & \citet{zhao2024ctnet} &  \\
SimpleConvTimeAgg & Task-specific & EEG, MEG, iEEG, fNIRS & \citet{defossez2022decoding} &  \\
FmriLinear & Task-specific & fMRI & -- &  \\
FmriMlp & Task-specific & fMRI & \citet{scotti2023reconstructing} &  \\
Identity & Task-specific & fMRI & -- &  \\
SiT & Task-specific & fMRI & \citet{dahan2022surface} &  \\
MS-SiT & Task-specific & fMRI & \citet{dahan2024multiscale} &  \\
BNT & Task-specific & fMRI & \citet{kan2022bnt} &  \\
BrainNetCNN & Task-specific & fMRI & \citet{kawahara2017brainnetcnn} &  \\
fNIRSNet & Task-specific & fNIRS & \citet{wang2023fnirsnet} &  \\
fNIRS-T & Task-specific & fNIRS & \citet{wang2022fnirst} &  \\
fNIRS-PreT & Task-specific & fNIRS & \citet{wang2022fnirst} &  \\
fNIRS4D & Task-specific & fNIRS & \citet{wang2026fnirs4d} &  \\
fNIRS-CNN1D & Task-specific & fNIRS & \citet{trakoolwilaiwan2018cnn} &  \\
\midrule
BENDR & Foundation model & EEG & \citet{kostas2021bendr} & \texttt{braindecode/\allowbreak{}braindecode-bendr}, with the contextualizer's input projection from the authors' release \\
BIOT & Foundation model & EEG & \citet{yang2023biot} & \texttt{braindecode/\allowbreak{}biot-pretrained-six-datasets-18chs} \\
LaBraM & Foundation model & EEG & \citet{jiang2024labram} & \texttt{braindecode/\allowbreak{}labram-pretrained} \\
CBraMod & Foundation model & EEG & \citet{wang2025cbramod} & \texttt{braindecode/\allowbreak{}cbramod-pretrained} \\
LUNA & Foundation model & EEG & \citet{doner2025luna} & \texttt{PulpBio/\allowbreak{}LUNA} (\texttt{LUNA\_large.safetensors}) \\
REVE & Foundation model & EEG, MEG & \citet{elouahidi2025reve} & \texttt{brain-bzh/\allowbreak{}reve-base} \\
EEGPT & Foundation model & EEG & \citet{wang2024eegpt} & \texttt{braindecode/\allowbreak{}eegpt-pretrained} \\
Signal-JEPA & Foundation model & EEG & \citet{guetschel2024sjepa} & \texttt{braindecode/\allowbreak{}signal-jepa\_without-chans} \\
CodeBrain & Foundation model & EEG & \citet{ding2025codebrain} & \texttt{braindecode/\allowbreak{}codebrain-pretrained} \\
EEG-DINO & Foundation model & EEG & \citet{wang2025eegdino} & \texttt{braindecode/\allowbreak{}eegdino-medium-pretrained} (student weights, revision \texttt{1e3f6f6f}) \\
NeuroRVQ & Foundation model & EEG & \citet{barmpas2025neurorvq} & \texttt{braindecode/\allowbreak{}neurorvq-eeg-pretrained} \\
ST-EEGFormer & Foundation model & EEG & \citet{yang2026steegformer} & \texttt{braindecode/\allowbreak{}STEEGFormer-base} \\
DIVER-1 & Foundation model & EEG, iEEG & \citet{han2025diver} & \texttt{braindecode/\allowbreak{}DIVER-1-1s-small} \\
BrainOmni & Foundation model & EEG, MEG & \citet{xiao2025brainomni} & \texttt{braindecode/\allowbreak{}brainomni-base-pretrained} \\
Brain-OF & Foundation model & EEG, MEG, fMRI & \citet{guo2026brainof} & \texttt{han-ning/\allowbreak{}Brain-OF-Base} \\
BBL & Foundation model & MEG & \citet{jayalath2025bbl} & \texttt{braindecode/\allowbreak{}bbl-pretrained} (the authors' Cam-CAN checkpoint) \\
MEG-XL & Foundation model & MEG & \citet{jayalath2026megxl} & \texttt{pnpl/\allowbreak{}MEG-XL} (\texttt{meg-xl-med.ckpt}) and \texttt{braindecode/\allowbreak{}megxl-pretrained} (\texttt{meg-xl-med-v2.ckpt}) \\
MEG-GPT & Foundation model & MEG & \citet{huang2026meggpt} & \texttt{braindecode/\allowbreak{}meggpt-pretrained} (the authors' Cam-CAN rest checkpoint) \\
BrainBERT & Foundation model & iEEG & \citet{wang2023brainbert} & \texttt{braindecode/\allowbreak{}brainbert-pretrained} \\
Brant & Foundation model & iEEG & \citet{zhang2023brant} & \texttt{braindecode/\allowbreak{}brant-pretrained} \\
BaRISTA & Foundation model & iEEG & \citet{oganesian2025barista} & \texttt{braindecode/\allowbreak{}BaRISTA-coords} \\
Du-IN & Foundation model & iEEG & \citet{zheng2024duin} & \texttt{braindecode/\allowbreak{}duin-pretrained} \\
PopT & Foundation model & iEEG & \citet{chau2024popt} & \texttt{braindecode/\allowbreak{}popt-pretrained}, on BrainBERT \\
MVPFormer & Foundation model & iEEG & \citet{carzaniga2025foundation} & \texttt{braindecode/\allowbreak{}mvpformer-s-pretrained} \\
EpiNT & Foundation model & iEEG & \citet{zhang2025epint} & \texttt{braindecode/\allowbreak{}epint-pretrained} \\
Brain-JEPA & Foundation model & fMRI & \citet{dong2024brainjepa} & authors' release (Google Drive) \\
Brain-Semantoks & Foundation model & fMRI & \citet{gijsen2026brainsemantoks} & \texttt{SamGijsen/\allowbreak{}Brain-Semantoks} \\
BrainHarmonix-F & Foundation model & fMRI & \citet{dong2025brainharmony} & authors' release (Google Drive) \\
BrainMass & Foundation model & fMRI & \citet{yang2024brainmass} & authors' release (GitHub \texttt{podismine/\allowbreak{}BrainMass}, revision \texttt{6543c98}, 16-layer checkpoint) \\
SwiFT & Foundation model & fMRI & \citet{kim2023swift} & authors' release (GitHub \texttt{Transconnectome/\allowbreak{}SwiFT}) \\
NeuroSTORM & Foundation model & fMRI & \citet{wang2025neurostorm} & \texttt{zxcvb20001/\allowbreak{}NeuroSTORM} \\
Omni-fMRI & Foundation model & fMRI & \citet{wang2026omni} & \texttt{OneMore1/\allowbreak{}Omni-fMRI} (\texttt{checkpoint.pth}, revision \texttt{0bd3c34}) \\
CortexMAE-F/V/P & Foundation model & fMRI & \citet{lane2026scaling} & \texttt{medarc/\allowbreak{}CortexMAE}, runs \texttt{input\_space\_v3/\allowbreak{}flat\_lr1e-3\_1} (F), \texttt{input\_space\_v3/\allowbreak{}mni\_cortex\_lr1e-3\_1} (V) and \texttt{input\_space\_v3/\allowbreak{}schaefer400\_lr3e-4\_1} (P) \\
CortexMAE-ReadyNeuro & Foundation model & fMRI & \citet{liu2026scaling} & \texttt{medarc/\allowbreak{}CortexMAE-ReadyNeuro} (\texttt{readyneuro-22373h/\allowbreak{}seed42}, revision \texttt{7b8f5e2}) \\
GeoNIRS & Foundation model & fNIRS & \citet{li2026geonirs} & \texttt{braindecode/\allowbreak{}geonirs-base-pretrained} (the authors' \texttt{geonirs\_base.pt}) \\
Jung-MAE & Foundation model & fNIRS & \citet{jung2025mae} & \texttt{braindecode/\allowbreak{}jungmae-pretrained} (the GeoNIRS authors' \texttt{jung\_mae.pt}) \\
MtReNIRS & Foundation model & fNIRS & \citet{chae2026mtrenirs} & \texttt{braindecode/\allowbreak{}mtrenirs-pretrained} \\
\midrule
\model (ours) & Foundation model & all & \Cref{sec:model} & \\
\end{longtable}}

All baselines use the splits, test sets and seeds of \Cref{sec:framework}. Trainable models share its optimizer and early stopping, up to per-model overrides in their \nb model configurations (\eg gradient clipping, precision or batch size). The dummy predictor and the handcrafted pipelines are fitted once on the training set.

\paragraph{Preprocessing.} Each device has a default preprocessing, used by the handcrafted pipelines and the task-specific architectures. On EEG and MEG (magnetometers and gradiometers): a band-pass filter (0.1--75~Hz), a notch filter (50 and 60~Hz) and resampling to 120~Hz. On iEEG (sEEG, ECoG and DBS contacts): the same filters up to 150~Hz and resampling to 512~Hz. On fNIRS: conversion to optical density, motion correction~\citep{fishburn2019temporal}, conversion to HbO and HbR concentrations, a band-pass filter (0.01--0.5~Hz) and resampling to 5~Hz. Each channel is then robustly scaled and clipped (at $\pm 20$; fNIRS, $\pm 5$). On fMRI, the preprocessed derivatives are read at 1~Hz in the input space of each model (\Cref{app:fmri}). Most foundation models instead read their input as in their original paper and code, with their own sampling rate, filters and normalization: \eg REVE at 200~Hz, filtered at 0.5--99.5~Hz and $z$-scored; MEG-XL at 50~Hz and 0.1--40~Hz; BrainOmni at 256~Hz and 0.1--96~Hz, normalized per sensor type. On fMRI, they read their own input space, parcellation and windows (\Cref{app:fmri_spaces}). Where a paper changes its preprocessing with the task, one setting is used on every task (\eg EEGPT at 0.1--96~Hz). The \nb configurations of each device (\texttt{neuralbench/defaults/<device>/config.yaml}) and of each model (\texttt{neuralbench/models/<model>.yaml}) give the exact settings.

\paragraph{Dummy and chance predictors.} The dummy predictor outputs the most frequent training class (single-label classification), draws each label with its training prevalence (multi-label classification), or outputs the mean of the training targets (regression, and retrieval, where it is the mean target embedding); its score is the lower bound of the \nb score (\Cref{eq:normalized_score}). The chance predictor is the default architecture of the device (EEGNet, or an MLP on fMRI) left at its random initialization (learning rate 0).

\paragraph{Handcrafted features.} \nb sets one pipeline per task. On EEG and MEG, event-locked tasks use xDAWN spatial filtering~\citep{rivet2009xdawn}, then a tangent-space projection of the covariance matrices~\citep{barachant2011multiclass} and a logistic regression. The other classification tasks (oscillatory, clinical and state) use the tangent-space projection alone with a logistic regression, and the regression and retrieval tasks use it with a ridge regression. SSVEP tasks on EEG use log co-spectra and a logistic regression. On iEEG, whose channels are the union of the contacts of a study, the signal is first averaged over the contacts in each of eight brain volumes (octants), as waveforms or log spectrograms, and then read by a logistic or ridge regression on standardized features. On fMRI, a linear probe reads the correlation of every pair of regions (connectome baseline). On fNIRS, the mean and slope of each channel over the window, followed by logistic regression (on \texttt{video}, tangent space and ridge regression).

\paragraph{Task-specific architectures.} Trained from scratch on each task. On EEG, MEG and iEEG: ShallowFBCSPNet and Deep4Net~\citep{schirrmeister2017deep}, EEGNet~\citep{lawhern2018eegnet}, BDTCN~\citep{gemein2020bdtcn}, EEGConformer~\citep{song2022eegconformer}, ATCNet~\citep{altaheri2022atcnet}, CTNet~\citep{zhao2024ctnet} and SimpleConvTimeAgg~\citep{defossez2022decoding}. On fMRI: FmriLinear (a linear model) and FmriMlp (a residual MLP adapted from MindEye~\citep{scotti2023reconstructing}, with 2.7M parameters), an identity baseline (a linear probe on the mean signal of each region or vertex over the window), the Surface Vision Transformer (SiT; its tiny configuration: 12 layers of width 192, 3 heads)~\citep{dahan2022surface} and its multiscale version (MS-SiT: four stages of width 96 to 768, each attending within windows of patches, shifted in every second block as in the authors' \texttt{MSSiT\_shifted}, and merging every four of them; 25.4M parameters)~\citep{dahan2024multiscale} on fsaverage surfaces, and the Brain Network Transformer (BNT)~\citep{kan2022bnt} and BrainNetCNN~\citep{kawahara2017brainnetcnn} on parcellated signals. On fNIRS: EEGNet, SimpleConvTimeAgg, fNIRSNet~\citep{wang2023fnirsnet}, fNIRS-T and fNIRS-PreT~\citep{wang2022fnirst}, fNIRS4D~\citep{wang2026fnirs4d} and fNIRS-CNN1D~\citep{trakoolwilaiwan2018cnn}, through their braindecode implementations~\citep{braindecode2026}. The six other EEG architectures are not run on fNIRS, as their pooling or dilations span more than 50 to 75 samples (10 to 15~s at 5~Hz).

\paragraph{Foundation models.} Each foundation model is evaluated with its public pretrained weights (\Cref{tab:baselines}), and is listed below by the devices of its pretraining. A model that cannot run on a task (\eg out of memory on long windows, or a montage without electrode positions) is reported as missing (\Cref{app:per_task}).

\paragraph{Multi-device foundation models.} BrainOmni~\citep{xiao2025brainomni} (EEG and MEG), Brain-OF~\citep{guo2026brainof} (EEG, MEG and fMRI, on Brainnetome-246 parcels for fMRI), DIVER-1~\citep{han2025diver} and EpiNT~\citep{zhang2025epint} (both scalp and intracranial EEG). BrainOmni, Brain-OF and DIVER-1 are evaluated on each device of their pretraining, and EpiNT on iEEG only in this version. \model is pretrained on all five devices (\Cref{sec:model}).

\paragraph{EEG foundation models.} BENDR~\citep{kostas2021bendr}, BIOT~\citep{yang2023biot}, LaBraM~\citep{jiang2024labram}, CBraMod~\citep{wang2025cbramod}, LUNA~\citep{doner2025luna}, REVE~\citep{elouahidi2025reve}, EEGPT~\citep{wang2024eegpt}, Signal-JEPA~\citep{guetschel2024sjepa}, CodeBrain~\citep{ding2025codebrain}, EEG-DINO~\citep{wang2025eegdino}, NeuroRVQ~\citep{barmpas2025neurorvq} and ST-EEGFormer~\citep{yang2026steegformer}. REVE is also evaluated on MEG, with each sensor at its own position (the configuration of the reported results) or moved to the nearest electrode of its position bank.

\paragraph{MEG foundation models.} BBL~\citep{jayalath2025bbl}, MEG-XL~\citep{jayalath2026megxl} and MEG-GPT~\citep{huang2026meggpt}. MEG-XL is evaluated with both released checkpoints, the second also pretrained on OMEGA and THINGS-MEG~\citep{hebart2023things}, and MEG-GPT's 52 source-space parcels are approximated by a trainable mixing of the sensors.

\paragraph{iEEG foundation models.} BrainBERT~\citep{wang2023brainbert}, Brant~\citep{zhang2023brant}, BaRISTA~\citep{oganesian2025barista}, Du-IN~\citep{zheng2024duin}, PopT~\citep{chau2024popt} and MVPFormer~\citep{carzaniga2025foundation}.

\paragraph{fMRI foundation models.} Each reads the input space of its pretraining (\Cref{app:fmri_spaces}): parcellated signals for Brain-JEPA~\citep{dong2024brainjepa}, Brain-Semantoks~\citep{gijsen2026brainsemantoks} and BrainHarmonix-F~\citep{dong2025brainharmony}, and their functional connectivity for BrainMass~\citep{yang2024brainmass}; MNI volumes for SwiFT~\citep{kim2023swift}, NeuroSTORM~\citep{wang2025neurostorm} and Omni-fMRI~\citep{wang2026omni}; and, for the CortexMAE models~\citep{lane2026scaling}, ViT-B masked autoencoders pretrained on 2.1k hours of HCP-YA rest and task runs, cortical flat maps (CortexMAE-F), cortical voxels in MNI space (CortexMAE-V) or the 400 Schaefer parcels (CortexMAE-P). CortexMAE-ReadyNeuro~\citep{liu2026scaling}, a ViT-L of the same recipe pretrained on 22.4k hours from 837 OpenNeuro studies in each subject's native space, is read on MNI volumes.

\paragraph{fNIRS foundation models.} GeoNIRS~\citep{li2026geonirs} (Base), Jung-MAE~\citep{jung2025mae} and MtReNIRS~\citep{chae2026mtrenirs}, through their braindecode implementations~\citep{braindecode2026}. Jung-MAE is the GeoNIRS authors' reimplementation, with their checkpoint pretrained on the eight datasets of GeoNIRS-Base.

\paragraph{Adaptation.} As in the first release of \nb~\citep{banville2026neuralbench}, foundation models share one training recipe, the adaptation strategies and hyperparameters of \Cref{app:adaptation}, so that the comparison reflects their architecture and pretraining rather than each paper's finetuning recipe, while their input follows their original paper and code (Preprocessing, above). The exceptions, set in each model's \nb configuration, are of three kinds. First, where the shared recipe fails to train a model, we use a value from its paper's range: under \probeft, BENDR and BrainOmni are finetuned at a peak learning rate of $10^{-5}$ instead of $10^{-4}$ (at $10^{-4}$, their training is unstable or stays at chance level once the encoder is released), and BENDR clips gradients at 0.5 instead of 1.0. Likewise, the tokenizers of BrainOmni and MEG-XL and the per-channel encoder of PopT stay frozen under \probeft, as these models are designed to be finetuned. Second, GPU memory: BrainBERT, BrainOmni (EEG) and ST-EEGFormer accumulate gradients up to the shared batch of 64, NeuroSTORM, SwiFT and Omni-fMRI, whose inputs are whole fMRI volumes, train with batches of 8 to 16, and eight models train in bf16 mixed precision (BrainBERT, Brant, DIVER-1, EEGPT, MEG-GPT, MVPFormer, REVE and ST-EEGFormer). Third, input length: MVPFormer and REVE with snapped sensors (MEG) pad their inputs to the length they require (2,560 samples and 1~s).

\paragraph{Low-rank adapter targets.}
\label{app:lora_targets}
\probelora uses adapters of rank 8 (scaling 16) on the layers that each model's authors adapt, when their paper or code specifies them, and otherwise on the query, key, value and output projections of the encoder's attention layers.

\FloatBarrier

\subsection{Datasets}
\label{app:licenses}

\paragraph{Data sources.}
All the datasets of this work are public recordings, obtained from the repositories on which their authors shared them: most from OpenNeuro~\citep{markiewicz2021openneuro} and NEMAR~\citep{delorme2022nemar}, the others from OSF~\citep{foster2017osf}, Zenodo~\citep{zenodo2013}, figshare~\citep{singh2011figshare}, PhysioNet~\citep{goldberger2000physiobank}, the Human Connectome Project's ConnectomeDB~\citep{hodge2016connectomedb}, the International Neuroimaging Data-sharing Initiative~\citep{mennes2013making}, BNCI Horizon 2020~\citep{brunner2015bnci} (through MOABB~\citep{jayaram2018moabb,moabb2025}), GigaDB~\citep{sneddon2012gigadb}, Dataverse~\citep{king2007dataverse}, the Data Archive for the BRAIN Initiative~\citep{duncan2023dabi}, the LONI Image and Data Archive~\citep{crawford2016ida}, and the Hugging Face Hub, DANDI, NITRC, the Neural Engineering Data Consortium of Temple University, G-Node GIN, Dryad, the Donders Repository, Synapse and Deep Blue Data.\footnote{In that order: \url{https://huggingface.co}, \url{https://dandiarchive.org} (\mbox{RRID:SCR\_017571}), \url{https://www.nitrc.org} (\mbox{RRID:SCR\_003430}), \url{https://isip.piconepress.com/projects/nedc}, \url{https://gin.g-node.org} (\mbox{RRID:SCR\_015864}), \url{https://datadryad.org}, \url{https://data.donders.ru.nl}, \url{https://www.synapse.org} (\mbox{RRID:SCR\_006307}) and \url{https://deepblue.lib.umich.edu/data}.} Each is downloaded from its original source under its terms of use, and no data are redistributed (\Cref{app:code}).

\paragraph{Stimuli.}

For the Spacetop dataset~\citep{jung2025spacetop}, used only in pretraining, only the fMRI recordings are used, not its stimuli (images, sounds and films).

\paragraph{Attribution.}
Some datasets are used under terms that require attribution; we credit them here. Of the datasets evaluated in \nbu: \citealt{arico2014influence}, \citealt{Faller_2012}, \citealt{Guger_2009}, Sleep-EDF~\citep{Kemp2000}, \citealt{scherer2012brain}, BCI Competition IV~\citep{Tangermann_2012}, Alljoined~\citep{xu2024alljoined}, \citealt{frauscher2018atlas} and \citealt{sundrani2025deep}. Of the datasets used in the pretraining of \model: \citealt{grundler2009task}, \citealt{H_hne_2011}, \citealt{falach2024annotated}, \citealt{frauscher2018high}, \citealt{goldblum2026implantable}, \citealt{arico2014influence}, \citealt{Faller_2012}, \citealt{Guger_2009}, \citealt{scherer2012brain} and BCI Competition IV~\citep{Tangermann_2012}.

\FloatBarrier

\subsection{Recipe of \model}
\label{sec:model}

\model is a masked autoencoder~\citep{he2022masked} over the tokens of a recording window.
These tokens encode the brain activity recorded by any device and, when stimuli were presented, the features that frozen pretrained models extract from these stimuli (\Cref{fig:data}a).
The architecture, optimizer and hyperparameters are shared by every device, but each device has its own tokenizer, which maps its recordings to patches and prediction targets.

\paragraph{Tokenizers.}
EEG and MEG are band-pass filtered (0.1--75~Hz) with notch filters at 50 and 60~Hz, resampled to 200~Hz, robustly scaled per channel and clipped at $\pm 20$.
Their 8-s windows of at most 64 channels are cut into 0.5-s patches (1,024 tokens), which the convolutional patch encoder of NeuroCLUS~\citep{zheng2026neuroclus} projects.
iEEG is filtered at 0.1--200~Hz with the same notch filters and resampled to 500~Hz, then scaled, clipped and cut as EEG, with its own convolutional patch encoder.
fMRI is resampled at 1~Hz on the fsLR 91k grayordinates (cortical surface and subcortical volume), 5~s after the stimuli, then detrended and $z$-scored per run.
It is divided into 407 regions, the 360 areas of the HCP multimodal parcellation~\citep{glasser2016multi} and 47 subcortical patches.
In each 16-s window, 128 of these regions are sampled and cut into 2-s patches (1,024 tokens).
Each region has its own input projection, of rank 64 and followed by a shared projection, and its own output projection.
fNIRS is converted to optical density, corrected for motion with TDDR~\citep{fishburn2019temporal}, converted to HbO and HbR, band-pass filtered (0.01--0.5~Hz), resampled to 5~Hz, robustly scaled and clipped at $\pm 5$, and read 5~s after the stimuli, as fMRI.
Source--detector pairs closer than 1.5~cm (short channels) are dropped, and in each 16-s window, 128 of the other pairs are sampled and cut into 2-s patches (1,024 tokens), each mapped by a linear projection.
Each token is embedded with Fourier features of the 3D position of its sensor, in one MNI space for every device~\citep{fonov_unbiased_2009}.
The positions of EEG and MEG sensors and of fNIRS pairs (the midpoint of each source--detector pair) are mapped from the head frame through the fsaverage template, and iEEG contacts and fMRI patches are read in their MNI coordinates.
Tokens also carry the type and orientation of MEG sensors, and the anatomical region in the Desikan--Killiany--Tourville (DKT) atlas~\citep{klein2012dkt} and the electrode type of iEEG contacts and fNIRS pairs.
Each token is also embedded with the time of its patch's center, from the start of the window.

\paragraph{Objective.}
For EEG, MEG, iEEG and fNIRS, the model predicts the codes of the masked $z$-scored patches under a residual vector quantizer~\citep{zeghidour2021soundstream}, with 4 levels of 512 codes (2,048 for iEEG) and a cross-entropy loss.
Because the $z$-scoring removes each patch's amplitude, the model also predicts the log standard deviation of each masked patch, and for iEEG the $z$-scored patch itself.
For fMRI, it regresses the masked $z$-scored patches, ignoring the vertices without signal, together with their mean and log standard deviation.
When stimuli were presented, their representations by Llama-3.2-3B~\citep{grattafiori2024llama3} (text), w2v-BERT~2.0~\citep{barrault2023seamless} (audio, including the soundtrack of videos) and DINOv2-L~\citep{oquab2024dinov2} (images and video frames) form a 20-Hz stimulus stream.
This stream is always fully masked and regressed, so that the encoder learns to decode the stimuli from brain activity alone.
Behavioral and clinical labels are not pretraining targets.

\paragraph{Architecture and pretraining.}
The encoder is a transformer with 4 register tokens~\citep{darcet2024vision} and a learned device embedding, and it processes only the visible tokens.
A decoder of 4 layers, half as wide as the encoder and shared by every modality, predicts the masked targets.
We define five sizes, from \modelsize{xtiny} (1.6M encoder parameters) to \modelsize{large} (308M), and release the four smallest, trained on the datasets cleared for release (\Cref{app:model_card}).
The pretraining corpus contains \npretrainhours hours from \npretrainsubjects subjects and \npretrainstudies public studies (training split, with subjects counted per study).
On each device, the studies with and without stimuli form two pools (fNIRS has a single pool).
Each pool receives a share of the training windows proportional to the fourth root of its hours, and within a pool, studies are drawn in proportion to the square root of their numbers of windows.
All models are trained with AdamW on batches of 1,024 windows, for 90,000 steps in the scaling experiments and ablations.
The \model compared with the other models (\Cref{sec:results}) is the \modelsize{large} trained longer, for 396,000 steps, with a warmup-stable-decay schedule.
Its learning rate rises linearly over 9,000 steps to a peak of $1.5\times10^{-4}$, stays constant up to step 360,000, then decays to 0 over the last 36,000 steps, as $1-\sqrt{t}$.
Its pretraining thus covers 406 million windows, about $4.2\times10^{11}$ tokens, for an estimated $2.3\times10^{20}$ training FLOPs.
It ran on a single node of 8 NVIDIA H100 GPUs with bf16 mixed precision and distributed data parallelism.
The stable phase took 66 hours and the decay 7.6 hours, about 73 hours of wall-clock time or 590 GPU-hours in total.
To pretrain on the datasets of \nbu without leaking test data, the test stimuli of every task are held out on every device, with the recording windows around them, and so are all recordings of the test and validation subjects of the tasks split by subject.
\Cref{tab:hyperparameters} gives all the pretraining hyperparameters.

\paragraph{Ablations.}
\Cref{fig:scaling}c--e compare the joint \modelsize{base} model, pretrained for 90,000 steps with this recipe, with three variants.
The first is the same architecture trained from scratch on each task, end to end with the same attentive probe.
The second is the same model pretrained without the stimulus targets, and the third is the same model pretrained on one device alone, with the same size, recipe and number of steps and a fifth of the joint batch.
The comparison uses the \nb score with \probeft, as paired differences with 95\,\% intervals over tasks resampled within task categories and over their finetuning seeds, and the results are in \Cref{app:ablations}.
The masking ratio, the residual-quantized targets, the fourth-root sampling of the pools, the depth of the decoder, the window and patch lengths and the stimulus encoders were fixed during the development of the recipe and are not ablated in this work.

\paragraph{Hyperparameters.}
\label{app:hyperparameters}
\Cref{tab:hyperparameters} gives the pretraining hyperparameters of \model.

\begin{table}[!htbp]
\caption{Pretraining hyperparameters of \model: the model of the results (\Cref{sec:model}) and the five sizes of the scaling experiments (\Cref{fig:scaling}). $d$: encoder width.}
\label{tab:hyperparameters}
\centering
\small
\begin{tabular}{l L{12.1cm}}
\toprule
Hyperparameter & Value \\
\midrule
Window duration & 8~s (EEG, MEG, iEEG) or 16~s (fMRI, fNIRS), non-overlapping (fMRI and fNIRS read 5~s later), within the stretches of recording outside the held-out \nb windows \\
Brain sampling rate & 200~Hz (EEG, MEG); 500~Hz (iEEG); 1~Hz (fMRI); 5~Hz (fNIRS)\\
Channels per window & 64, drawn at random, with a fixed seed in validation (EEG, MEG, iEEG); 128 of the 407 areas (fMRI); 128 source--detector pairs (fNIRS)\\
Brain patch & 1 channel $\times$ 0.5~s (EEG, MEG, iEEG); 1 area $\times$ 2~s (fMRI); 1 source--detector pair (HbO and HbR) $\times$ 2~s (fNIRS)\\
Brain tokens per window & 1,024 \\
Patch projection & convolution stack of NeuroCLUS: 4 convolutions of 128 channels, kernels 9 / 7 / 3 / 3, strides 5 / 4 / 2 / 2, GroupNorm and GELU, flattened and projected linearly (EEG, MEG, iEEG); one projection per area, rank 64, then shared (fMRI); linear (fNIRS)\\
Brain mask ratio & 75\% (exactly 75\% of each window's brain tokens, at random); stimulus stream always masked \\
Residual quantizer & EEG, MEG, iEEG, fNIRS: 4 levels $\times$ 512 codes (iEEG: 4 $\times$ 2,048); $k$-means init., EMA updates (decay 0.99), frozen after 1,000 steps; none for fMRI \\
Brain loss & EEG, MEG, iEEG, fNIRS: cross-entropy, label smoothing 0.1, normalized by $\ln K$, plus the MSE of the regressed log standard deviation of the patch, weight 1 (iEEG: and the MSE of the regressed $z$-scored patch, weight 1); fMRI: MSE of the $z$-scored patch, one linear readout per patch, and of its mean and log standard deviation, weight 2; the error of each regressed statistic is divided by its variance over the batch \\
Stimulus features & Llama-3.2-3B, w2v-BERT 2.0 and DINOv2 ViT-L, each read at 2/3 of its depth, concatenated at 20~Hz; MSE \\
Stimulus dropout & stimulus targets kept with probability $\min(1, 33/r)$, $r$: presentations per stimulus in the study \\
Encoder & sizes \modelsize{xtiny} / \modelsize{tiny} / \modelsize{small} / \modelsize{base} / \modelsize{large}: dim.\ 128 / 192 / 384 / 768 / 1024; depth 6 / 12 / 12 / 12 / 24; heads 2 / 3 / 6 / 12 / 16; 1.6M / 5.3M / 21M / 85M / 308M parameters (transformer layers; the \modelsize{large} with the input layers of the five devices: 354M); Llama-style blocks (RMSNorm, SwiGLU) with bidirectional attention, positions entering only through the token embeddings \\
Decoder & shared by brain and stimulus tokens; 4 layers, dim.\ $d/2$, as many heads as the encoder \\
Register tokens & 4; learned modality embeddings; no dropout \\
Optimizer & AdamW, weight decay 0.02, $\beta_2$ 0.999 (0.95 for \modelsize{large}), gradient clipping 1.0 \\
Peak learning rate $\eta$ & $2\times10^{-4} \cdot 768/d$, \ie $1.2\times10^{-3}$ / $8\times10^{-4}$ / $4\times10^{-4}$ / $2\times10^{-4}$ / $1.5\times10^{-4}$ (\modelsize{xtiny} to \modelsize{large}) \\
Learning rate schedule & one-cycle, $\eta/20 \to \eta \to \eta/20$, 10\% warmup, cosine; $\beta_1$ cycled $0.95 \to 0.85 \to 0.95$ (PyTorch default); the model of the results: warmup-stable-decay, linear from $\eta/20$ to $\eta$ over 9,000 steps, constant up to step 360,000, then $1-\sqrt{t}$ to 0 at step 396,000; $\beta_1$ 0.9 \\
Study sampling & each pool of studies (two per device, one for fNIRS) a share $\propto$ hours$^{1/4}$, \ie EEG 29\,\%, MEG 15\,\%, iEEG 30\,\%, fMRI 17\,\%, fNIRS 9\,\%, temperature 0.5 within a pool (shares $\propto$ windows$^{0.5}$); the same for every model \\
Batch size & 1,024 windows for every model, on 8 H100 GPUs \\
Training length & 90,000 steps, whatever the number of devices; the model of the results: 396,000 steps \\
Checkpoint & best validation loss on the brain tokens; no early stopping \\
Validation split & 5\% of the recordings; the same 30,720 windows at every validation (every 3,000 steps) \\
Precision & bf16, \texttt{torch.compile} \\
\bottomrule
\end{tabular}
\end{table}

\FloatBarrier

\subsection{Model card of \model}
\label{app:model_card}

\begin{table}[!htbp]
\caption{Model card of \model.}
\label{tab:model_card}
\centering
\small
\begin{tabular}{l L{12.4cm}}
\toprule
Model & \model: a masked autoencoder of brain recordings from \devicelistreport (\Cref{sec:model}); the \modelsize{large} trained for 396,000 steps with a warmup-stable-decay schedule. \\
Developers & Brain \& AI team, Meta FAIR, and the co-authors of this work. \\
Architecture & Transformer encoder with 4 register tokens and a learned device embedding; device tokenizers (positioned patches of 0.5~s for EEG, MEG and iEEG, 2-s patches of cortical areas and subcortical regions for fMRI and of source--detector pairs for fNIRS); a shared decoder of 4 layers, used for pretraining only (\Cref{tab:hyperparameters}). \\
Sizes & Encoders of 1.6M (\modelsize{xtiny}), 5.3M (\modelsize{tiny}), 21M (\modelsize{small}), 85M (\modelsize{base}) and 308M (\modelsize{large}) parameters (354M for the \modelsize{large} with the input layers of the five devices); the four smallest are released, \texttt{facebook/universal-brain-\{xtiny, tiny, small, base\}} on the Hugging Face Hub (version 0.1), trained with the 90,000-step recipe of the scaling experiments (\Cref{fig:scaling}) on the pretraining studies cleared for release, so they are not the runs of this work. \\
Input & non-overlapping 8-s windows of one device (16~s for fMRI and fNIRS): EEG or MEG channels at 200~Hz, or iEEG contacts at 500~Hz (any number; in pretraining, a random subset of at most 64), with their 3D positions in MNI space (iEEG and fNIRS with anatomical regions); fMRI on the fsLR 91k grayordinates (cortex and subcortex) at 1~Hz; fNIRS HbO and HbR of source--detector pairs at 5~Hz (at most 128 in pretraining), with their positions; fMRI and fNIRS read 5~s after the stimuli. \\
Output & One embedding per brain token, to be read by a probe and adapted to a downstream task (\Cref{sec:framework}). \\
Training data & \npretrainhours hours of public recordings from \npretrainsubjects subjects and \npretrainstudies studies: iEEG 61.1k hours (207 studies, 4.1k subjects), EEG 42.3k (108 studies, 22.0k subjects), fMRI 6.5k (63 studies, 7.7k subjects), MEG 1.6k (68 studies, 1.9k subjects), fNIRS 1.5k (80 studies, 2.4k subjects; training split, subjects counted per study); stimulus features from Llama-3.2-3B, w2v-BERT~2.0 and DINOv2-L where stimuli were presented (no behavioral or clinical labels); the test data of \nbu held out (\Cref{sec:model}). \\ %
Training & Masked prediction (75\,\%) of residual-quantized codes (EEG, MEG, iEEG, fNIRS) and of the patches themselves (fMRI, iEEG), and of the stimulus features; AdamW, warmup-stable-decay schedule (peak learning rate $1.5\times10^{-4}$, decay to 0 over the last 36,000 steps), 396,000 steps of 1,024 windows, pools of studies drawn in proportion to the fourth root of their hours, bf16, on 8 H100 GPUs (the other sizes: \Cref{tab:hyperparameters}); compute: about 590 GPU-hours (73 h on 8 H100 GPUs). \\
Evaluation & \nbu, \probeft (\Cref{fig:performance}a): it scores \jointlpfteeg (EEG), \jointlpftmeg (MEG), \jointlpftieeg (iEEG), \jointlpftfmri (fMRI) and \jointlpftfnirs (fNIRS). \\
License & \nb code and \model code: MIT; \model weights: CC BY-NC 4.0. \\
Intended use & Research on brain decoding and brain foundation models: extracting features from, or finetuning on, research recordings of \devicelistreport, and comparing models on \nbu. \\
Out-of-scope use & Clinical diagnosis, monitoring or any decision about an individual; inferring the traits, mental states or health of people; use without validation on the target population, device and task. \\
Limitations & Pretrained on public research datasets, whose populations, devices and paradigms are not representative of every use; performance varies widely across tasks and devices, and some categories remain close to the dummy predictor (\Cref{sec:analysis}); several pretraining datasets are also benchmark datasets, with their test data held out; one pretraining seed per configuration. \\
Ethics & Previously published datasets only, collected by their authors under the approval of their ethics committees; no data are redistributed. \\
\bottomrule
\end{tabular}
\end{table}

\subsection{Typing and seizure detection examples}
\label{app:examples_methods}

\begin{figure}[!ht]
    \centering
    \includegraphics[width=0.7\linewidth]{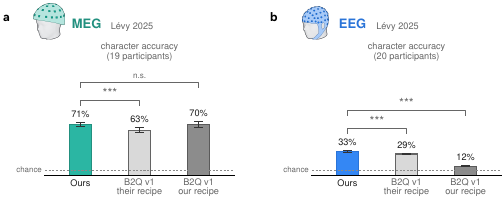}
    \caption{\textbf{Typing, \model against Brain2Qwerty v1 with its own recipe and with the recipe of \nb.} Median character accuracy over the test sentences after the language model, on the \texttt{typing} task of \textbf{(a)} \nbmeg (19 participants, 1,009 test sentences) and \textbf{(b)} \nbeeg (20 participants, 772 test sentences). Whiskers show 95\,\% bootstrap intervals over participants, stars a paired Wilcoxon test over the participants' median error rates (\model against each), and the gray line chance (random keys).}
    \label{fig:typing_b2q}
\end{figure}

\paragraph{Typing (\Cref{fig:examples}b).}
We use the 29 keys, 23 participants and split of the MEG \texttt{typing} task of \nbmeg~\citep{levy2025brain}, whose 26 test sentences differ from the 84 training ones.
\model reads each keystroke over the \nb window, and the attentive probe pools it into one embedding that feeds the sentence transformer of Brain2Qwerty v1 and a linear layer to the keys, trained with the encoder frozen for up to 20 epochs and then finetuned for up to 30.
Brain2Qwerty v1 is retrained on the same data with its released code, its own inputs and its own training recipe.
Retrained on its own inputs with the recipe of \nb, Brain2Qwerty v1 reaches a median character accuracy comparable to \model.
For all models, Llama-3.2-3B~\citep{grattafiori2024llama3} corrects the decoded keys through a beam search weighted on the validation sentences.
\Cref{fig:typing_b2q} compares the three models on this task and on the EEG \texttt{typing} task of \nbeeg, where Brain2Qwerty v1 does not train with the recipe of \nb.

\paragraph{Seizure detection (\Cref{fig:examples}c).}
Every detector is trained on the training split of a public corpus of clinical scalp EEG with annotated seizures, selected on its development split and scored on its 43 evaluation patients.
\model reads each referential channel with its own preprocessing, and a head with attention over the channels and dilated convolutions over 60~s around each 0.5-s step (not causal) is trained with the LP-FT recipe on 120-s crops (three seeds).
SeizureTransformer~\citep{wu2025seizuretransformer} is retrained on the same corpus with its released code.
All detectors share the same post-processing and the same threshold, one false alarm per hour on the development set, and seizures are scored as events with the SzCORE rules.

\section{Supplementary Results}
\label{app:secondary}
\label{app:results}

\FloatBarrier
\subsection{Per-task results}
\label{app:per_task}

\begin{figure}[p]
    \centering
    \includegraphics[width=\linewidth]{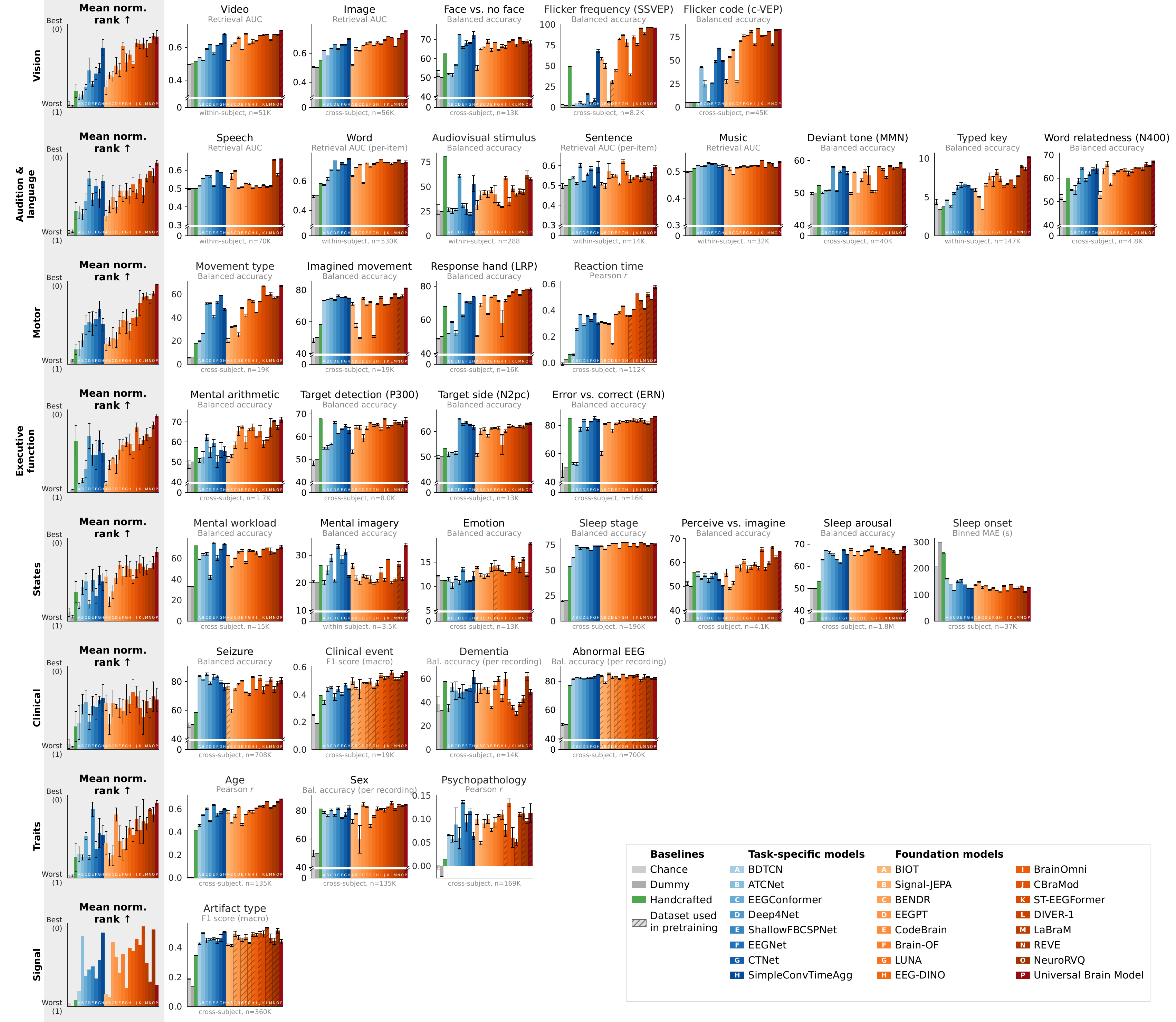}%
    \caption{Per-task results on \nbeeg (foundation models with \probeft; mean and standard error over three seeds). Left column: mean normalized rank per category. Task-specific and foundation models each from the lowest \nb score to the highest, \model (dark red) last. Hatched bars: dataset used in the model's pretraining, even with the task's test data held out. Signal: reported, not scored.}
    \label{fig:per_task_eeg}
\end{figure}

\begin{figure}[p]
    \centering
    \includegraphics[width=\linewidth]{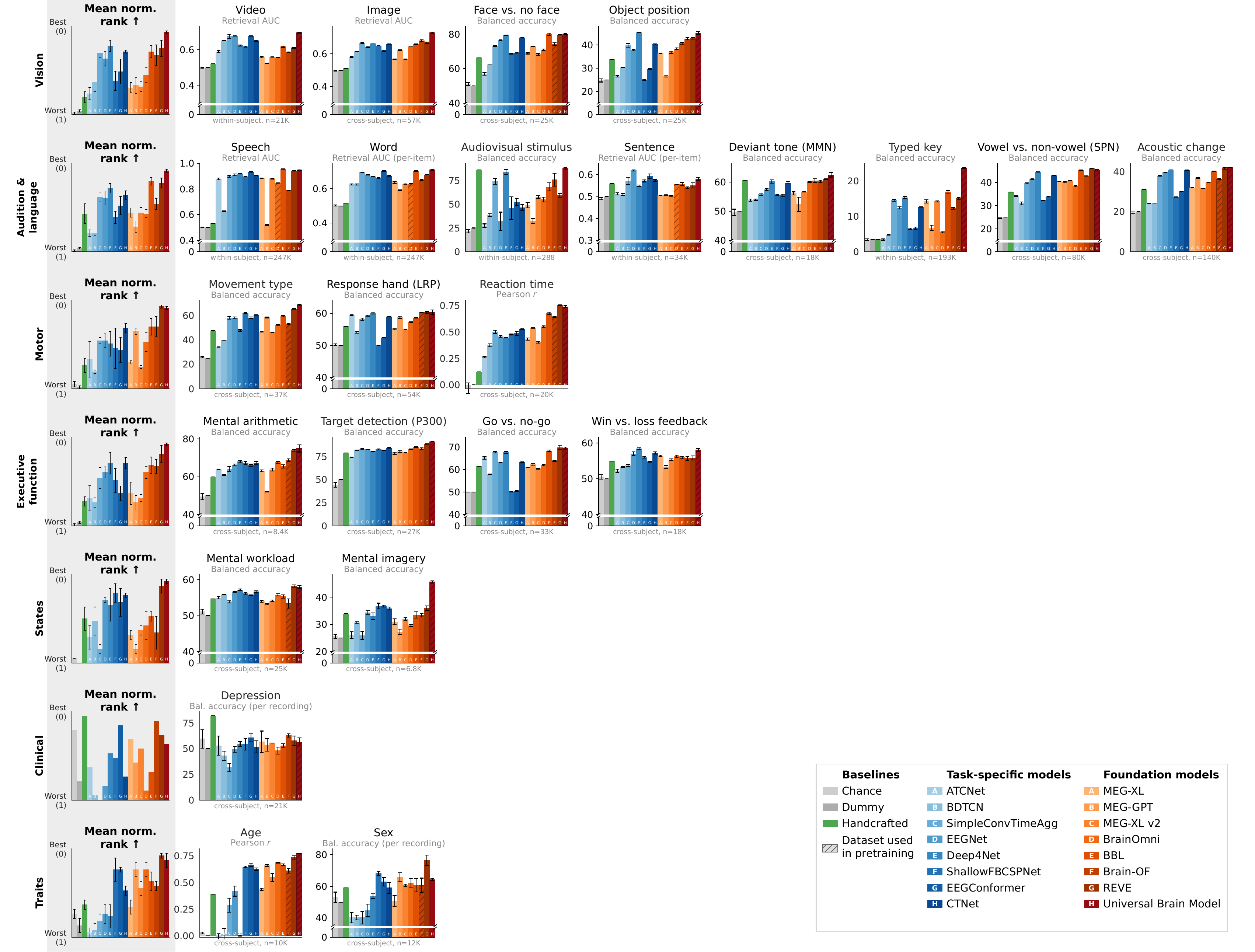}
    \caption{Per-task results on \nbmeg (foundation models with \probeft; mean and standard error over three seeds). Left column: mean normalized rank per category. Task-specific and foundation models each from the lowest \nb score to the highest, \model (dark red) last. Hatched bars: dataset used in the model's pretraining, even with the task's test data held out.}
    \label{fig:per_task_meg}
\end{figure}

\begin{figure}[p]
    \centering
    \includegraphics[width=\linewidth]{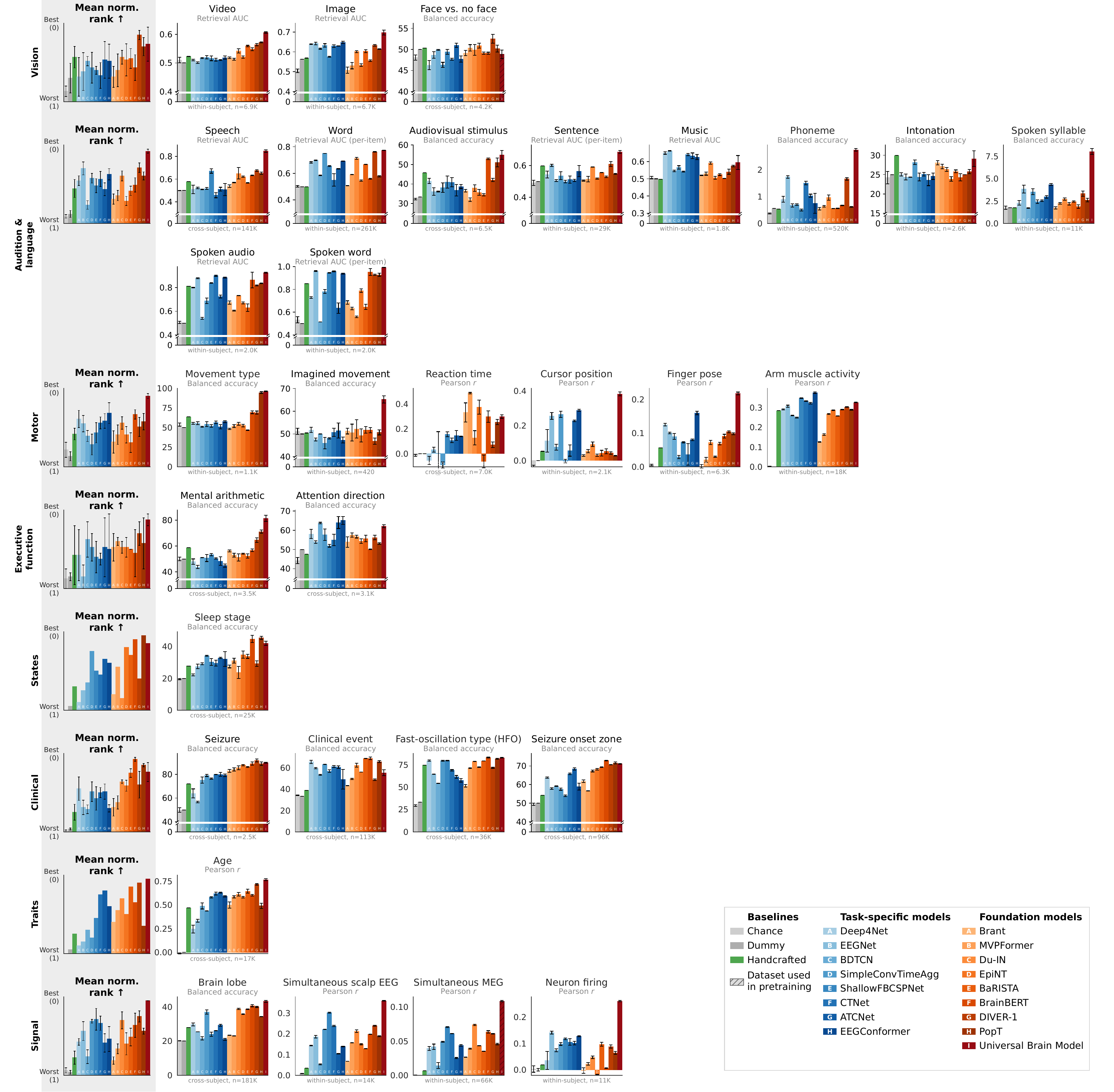}
    \caption{Per-task results on \nbieeg (foundation models with \probeft; mean and standard error over three seeds). Left column: mean normalized rank per category; Audition \& language continues on a second row, its rank over all ten tasks. Task-specific and foundation models each from the lowest \nb score to the highest, \model (dark red) last. Hatched bars: dataset used in the model's pretraining, even with the task's test data held out. Signal: reported, not scored.}
    \label{fig:per_task_ieeg}
\end{figure}

\begin{figure}[p]
    \centering
    \includegraphics[width=\linewidth]{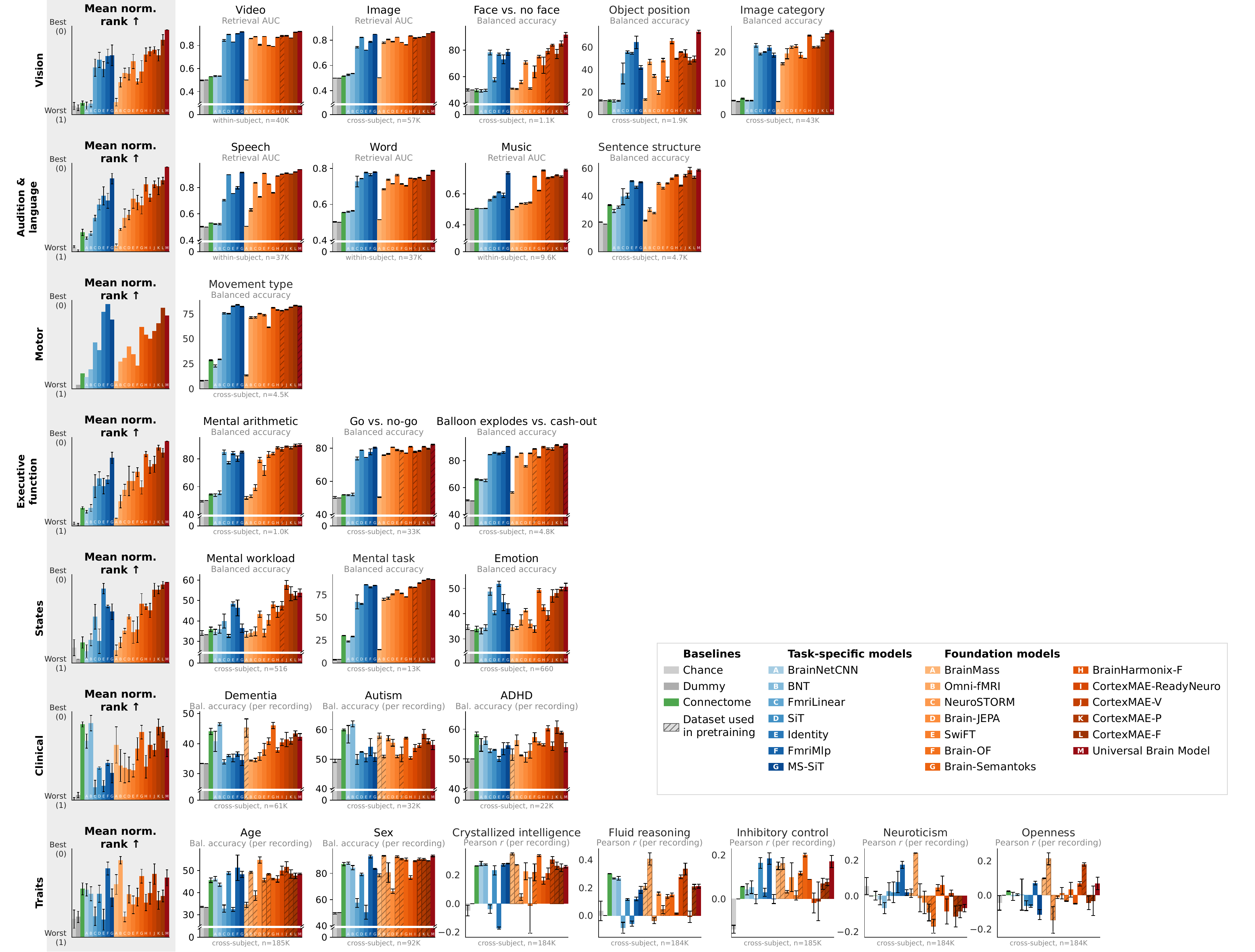}
    \caption{Per-task results on \nbfmri (foundation models with \probeft; mean and standard error over three seeds). Left column: mean normalized rank per category. Task-specific and foundation models each from the lowest \nb score to the highest, \model (dark red) last; Connectome drawn as handcrafted features. Hatched bars: dataset used in the model's pretraining.}
    \label{fig:per_task_fmri}
\end{figure}

\begin{figure}[p]
    \centering
    \includegraphics[width=\linewidth]{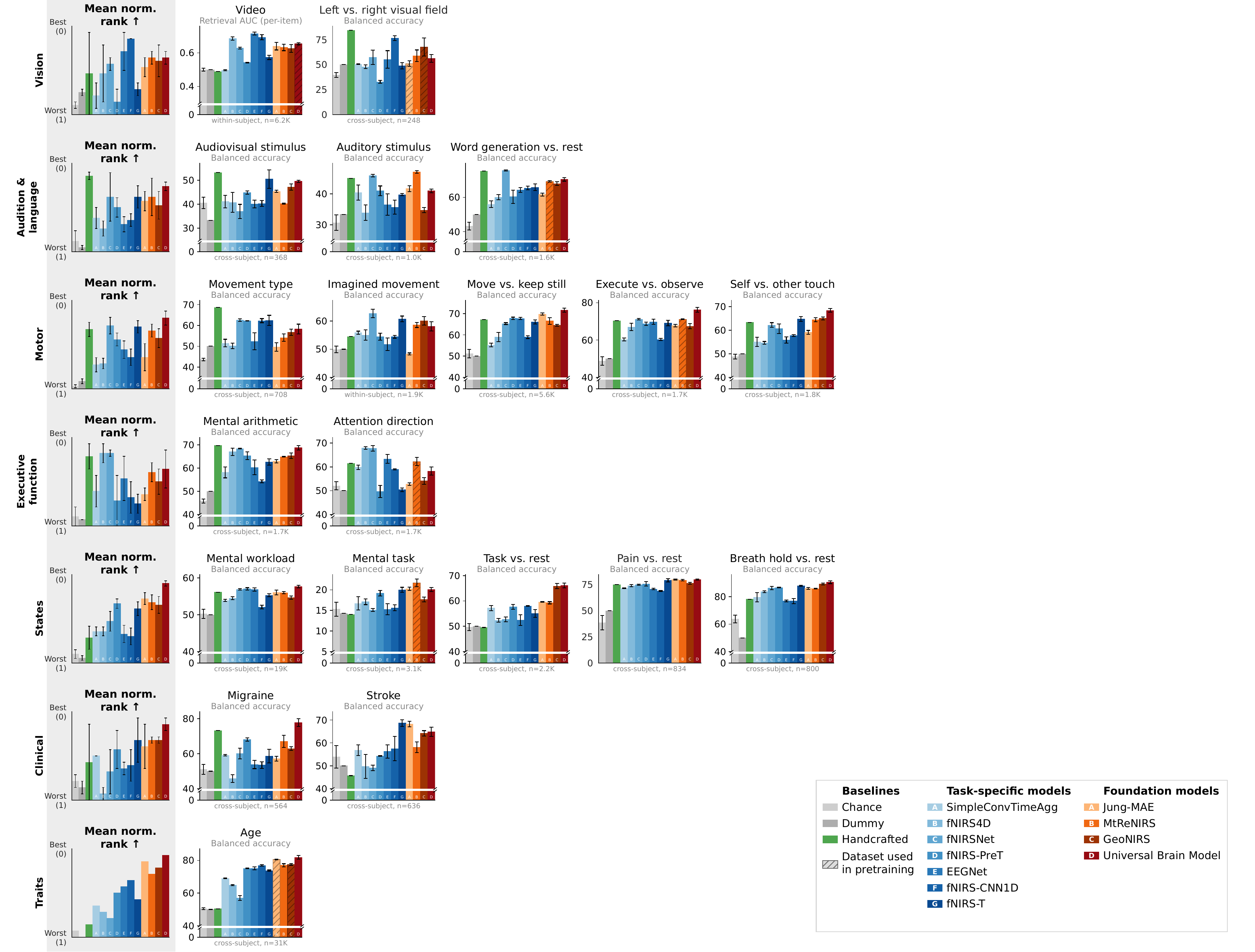}
    \caption{Per-task results on \nbfnirs (foundation models with \probeft; mean and standard error over three seeds). Left column: mean normalized rank per category. Task-specific and foundation models each from the lowest \nb score to the highest, \model (dark red) last. Hatched bars: dataset used in the model's pretraining, even with the task's test data held out.}
    \label{fig:per_task_fnirs}
\end{figure}

\Cref{fig:per_task_eeg,fig:per_task_meg,fig:per_task_ieeg,fig:per_task_fmri,fig:per_task_fnirs} give the score of every model on every task of \nbu (foundation models with \probeft; mean and standard error over three seeds), with each category's mean normalized rank.
The score of every model on every task under each of the four adaptation strategies, \model included, with every seed, can be explored in the \nb documentation and its leaderboards.

On \nbieeg, 18 of the 216 scores of the other foundation models on the scored tasks sit at the dummy (mean within 1 point of it, seed standard deviation below 1 point; \Cref{fig:per_task_ieeg}), 14 of them on \texttt{phoneme} and \texttt{syllable}, on which no task-specific architecture exceeds the dummy by more than 1.2 and 2.6 points either (\model: 2.2 and 6.4).
The other four (Brant on \texttt{pose}, BrainBERT on \texttt{attention direction} and \texttt{music}, DIVER-1 on \texttt{intonation}) reflect model limitations rather than integration errors.

\FloatBarrier

\subsection{Ablations}
\label{app:ablations}
In the ablations of \Cref{sec:model} (\Cref{fig:scaling}c--e), pretraining adds 10.4 points on average over training from scratch, from 8.7 on \nbfmri to 14.3 on \nbmeg, with intervals that exclude zero on every device.
Predicting the stimulus features adds 1.6 points on average, significantly on \nbmeg ($+2.4$) and \nbfmri ($+1.9$), but not on \nbeeg ($+0.7$), \nbieeg ($+0.3$) or \nbfnirs ($+2.6$), although stimuli accompany only 3\,\% of the pretraining hours.
Pretraining jointly on the five devices rather than on one adds 1.0 point on average, significantly on \nbmeg ($+2.9$) and \nbieeg ($+1.4$), and costs nothing elsewhere (from $-0.3$ on \nbfmri to $+0.7$ on \nbfnirs).

\subsection{A family of model sizes}
\label{app:scaling_family}
\begin{figure}[!ht]  %
    \centering
    \includegraphics[width=\linewidth]{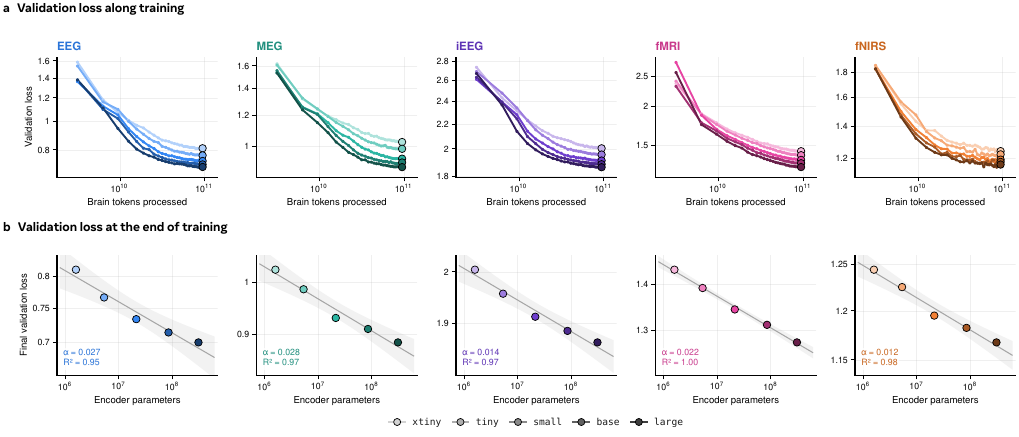}
    \caption{\textbf{Larger models are more sample-efficient.} The five sizes of \model (the runs of \Cref{fig:scaling}a), which share the same training (\Cref{app:scaling_family}), per device. \textbf{(a)} Validation loss of the masked brain tokens against the number of brain tokens processed in pretraining, one point every 3,000 steps. \textbf{(b)} The end-of-training validation loss (the large dots of a) against the number of encoder parameters, with a power law $L = a N^{-\alpha}$ fitted in log-log space (line; shaded: its 95\,\% confidence band).}
    \label{fig:scaling_tokens}
\end{figure}

We designed \model as a family of sizes trained with the same recipe, so that size is the only factor that varies.
The five sizes of the scaling experiments, \modelsize{xtiny} to \modelsize{large} (1.6M to 308M encoder parameters), see the same data in the same way. They share the corpus, sampling and masking, the batches of 1,024 windows and the 90,000 steps, \ie the same 92M windows and 94B brain tokens each, and only their peak learning rate is scaled with the encoder width (\Cref{tab:hyperparameters}).
After the first 9.4B tokens (9,000 steps), each larger size has a lower validation loss than the smaller ones at every point on EEG, MEG, iEEG and fMRI, so it reaches a given loss after fewer tokens (\Cref{fig:scaling_tokens}).
Together with the power law of \Cref{sec:scaling}, this corroborates that larger models are more sample-efficient, as observed for language models~\citep{kaplan2020scaling}.

\subsection{Robustness to degraded data}
\label{sec:robustness}

\begin{figure}[tp]
    \centering
    \includegraphics[width=\linewidth]{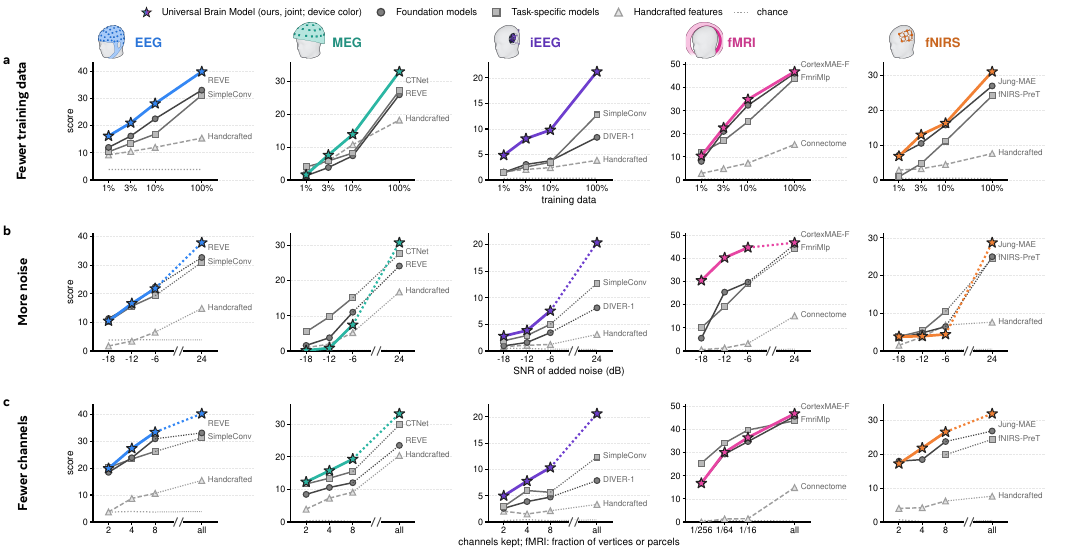}
    \caption{\textbf{Robustness.} Normalized score (mean over the swept tasks; 0: dummy predictor, 100: perfect) as the data degrade, on the tasks of the \textit{Lite} suites (\Cref{tab:lite_suites}; five seeds): fewer training data, more noise (signal-to-noise ratio of noise added at the clean amplitude) and fewer channels (fMRI: a fraction of each model's input spatial units, random grayordinates for \model, random flat-map pixels for CortexMAE-F, evenly spread vertices for FmriMlp and parcels for Connectome). Training data and fMRI spatial units are on log axes, channels in octaves and noise in dB; the near-clean point (24~dB SNR and all channels) comes last, past an axis break. Each line is the best model of its type on the clean data, named at its right end. Foundation models: frozen encoder with the attentive probe; task-specific models and handcrafted features are trained on the degraded data. \model: the \modelsize{large} compared in \Cref{sec:results}.}
    \label{fig:robustness}
\end{figure}

To test our model in data-constrained edge cases, we degrade the tasks of the \textit{Lite} suites (\Cref{tab:lite_suites}) with fewer training examples (1 to 100\,\% of the training set), added noise (signal-to-noise ratio from $-18$ to 24~dB) and fewer channels (2 to all; fMRI: a fraction of the grayordinates or vertices), and compare \model, frozen and read by the attentive probe, with the best foundation model, frozen, the best task-specific model and handcrafted features (\Cref{fig:robustness}).
\paragraph{Sweep protocol.}
\label{app:capability_protocol}
The noise and sparsity sweeps (\Cref{fig:robustness}) degrade the training, validation and test data alike (the few-shot sweep reduces the training and validation sets only). They measure how well a model learns from degraded recordings, not how well it withstands degradation at test time.
Their subscores are absolute (0: dummy predictor), so they also follow the clean score.
The opposite protocol, which trains and selects each model on clean data and degrades only the test data (dropped channels set to zero), was run on \nbeeg only (seven models frozen or with \probeft, three seeds).
It is much harsher because at $-6$~dB of noise, the median model keeps 9\,\% of its score at the mildest level, against 48\,\% when every split is degraded, and with 8 channels it keeps 17\,\%, against 87\,\%, so that most models fall to the dummy predictor.
The two protocols also rank the models differently (Kendall $\tau$ of $-0.05$ for noise and 0.14 for sparsity).
We therefore keep the sweeps that degrade every split, and scoring robustness to a degradation unseen in training would need milder levels.

\paragraph{Scores under each sweep.}
\Cref{fig:robustness} shows the scores at each level of the sweeps.
With fewer training data, \model scores highest on every device from 3\,\% of the training set, and already at 1\,\% on \nbeeg and \nbieeg, so its pretrained representation reduces the labeled data a task needs.
With fewer channels, it is first with 8 channels on every device but \nbfmri, and with 2 channels on \nbmeg and \nbieeg, consistent with an encoder that embeds each channel with its position.
On \nbfmri, FmriMlp, trained on the remaining vertices, leads below the full set of grayordinates.
With added noise, the picture depends on the device. \model is by far the most robust on \nbfmri, where it keeps 65\,\% of its score at $-18$~dB, possibly because it saw fMRI data of variable quality in pretraining. On the other devices, it is level with or below the best models, mostly task-specific models trained on the noisy data, whereas its encoder stays frozen.

\subsection{Cross-modality}
\label{app:crossmodal}
\begin{figure}[tp]
    \centering
    \includegraphics[width=\linewidth]{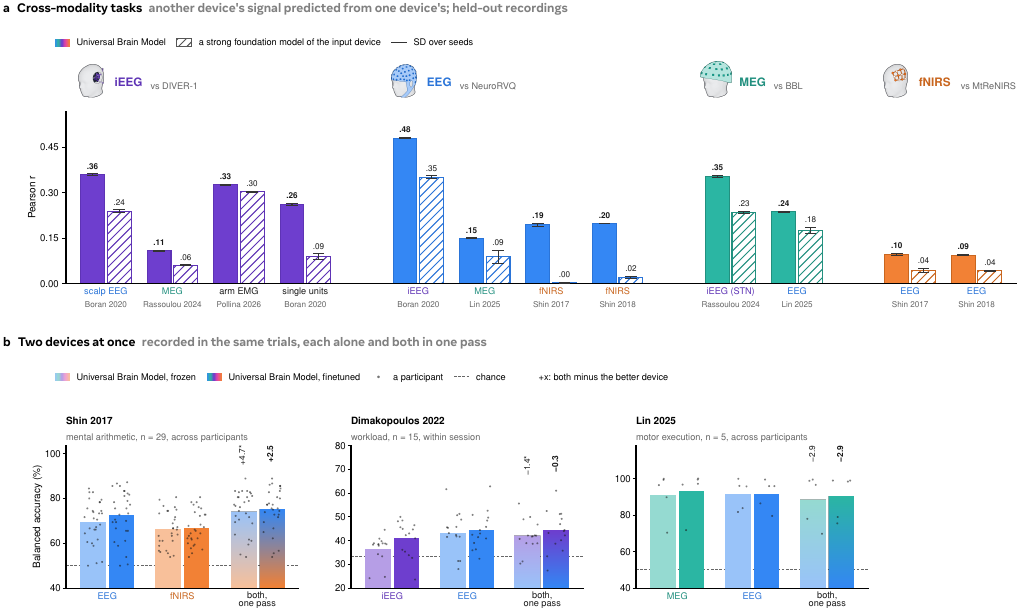}
    \caption{\textbf{Cross-modality.} \textbf{(a)} The signal of another device predicted from one device's simultaneous recording (\nb's cross-modality tasks, \probeft; iEEG: \citet{boran2020dataset}, \citet{rassoulou2024exploring}, \citet{pollina2026decoupling}; EEG: \citet{boran2020dataset}, \citet{lin2025somatomotor}, \citet{shin2017open,shin2018simultaneous}; MEG: \citet{rassoulou2024exploring}, with the iEEG of the subthalamic nucleus, and \citet{lin2025somatomotor}; fNIRS: \citet{shin2017open,shin2018simultaneous}): Pearson $r$ per held-out recording, mean $\pm$ SD over three seeds, against a strong foundation model of the input device (iEEG: DIVER-1; EEG: NeuroRVQ; MEG: BBL; fNIRS: MtReNIRS); \model and DIVER-1 as in \Cref{fig:performance}. \textbf{(b)} A task's labels decoded from each of two simultaneously recorded devices and from both at once, in a single forward pass of \model, frozen and finetuned with \nb's attentive probe (\citet{shin2017open}, \citet{dimakopoulos2022information}: contiguous folds within each session, \citet{lin2025somatomotor}); balanced accuracy; above the both bars: the gain over the better device alone (mean paired difference over participants; *: $p < 0.05$, Wilcoxon).}
    \label{fig:crossmodal}
\end{figure}

\model is pretrained on several devices with one shared encoder, but its pretraining treats each device's recordings separately and no objective asks the representations of two devices recorded at the same time to agree. We test what this shared encoder nonetheless captures across devices, in two ways (\Cref{fig:crossmodal}).
First, cross-modality tasks predict the signal of one device from another device recorded simultaneously, \eg the scalp EEG or the firing of single neurons from intracranial electrodes, or the iEEG of the subthalamic nucleus from MEG. If the representation of a device keeps the neural sources that the other device also records, a probe can read the other device's signal from it. \model and a strong foundation model of the input device are finetuned with the same protocol (\probeft) and scored by the Pearson correlation between the predicted and recorded signals on held-out recordings.
Second, on some of these datasets where two devices are recorded in the same trials, we decode the same labels from each device alone and from both in one forward pass, which \model allows by design. If the two devices carry complementary information and the encoder can combine them, decoding from both should beat the better device alone.

\model decodes one device from another well and leads the foundation model run on the input device on every cross-modality task (\Cref{fig:crossmodal}a), often by a wide margin (0.36 against 0.24 (DIVER-1) for scalp EEG from iEEG, 0.26 against 0.09 for single units from iEEG, 0.48 against 0.35 (NeuroRVQ) for iEEG from EEG and 0.35 against 0.23 (BBL) for subthalamic iEEG from MEG).
Decoding from two simultaneous devices, in contrast, helps on only one of the three datasets (\Cref{fig:crossmodal}b). With \model frozen and then finetuned, both devices in one forward pass beat the better device alone by 4.7 and 2.5 points for \texttt{mental arithmetic} from EEG and fNIRS, the first gain being significant. For \texttt{mental workload} from iEEG and scalp EEG, they lose 1.4 and 0.3 points, the first drop being significant. For \texttt{motor execution} from MEG and EEG, where each device alone is already near ceiling, they lose 2.9 points each.

The shared encoder thus represents each device in a way from which the others can be predicted, but combines two devices into a better decoder on only one of three datasets. Adding simultaneous recordings of several devices to pretraining, with an objective that aligns their representations of the same moment, is a natural next step toward a model that combines devices rather than only translating between them.

\subsection{Oscillatory power in the tokens}
\label{app:oscillatory_power}
\begin{figure}[ht]
    \centering
    \includegraphics[width=0.7\linewidth]{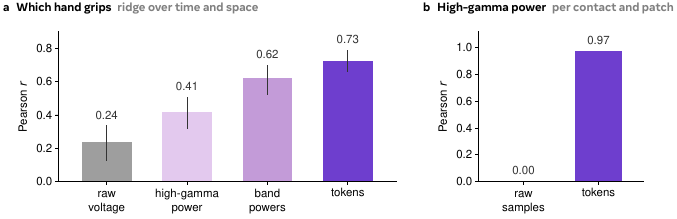}
    \caption{\textbf{Oscillatory power in the tokens.} iEEG \texttt{motor execution}~\citep{merk2022electrocorticography} (which hand grips), with the windows, split and ridge regressions over time and space of \Cref{fig:interpretability}. \textbf{(a)} Pearson $r$ of the ridge on the raw voltage, on the log high-gamma power (70--150~Hz) of each contact and patch, on its log power in five bands (4--150~Hz) and on the frozen tokens of \model; 95\,\% bootstrap intervals over test runs. \textbf{(b)} Pearson $r$ of the high-gamma power of each contact and patch predicted by a linear ridge from the contact's token or from its raw samples.}
    \label{fig:oscillatory_power}
\end{figure}

On iEEG \texttt{motor execution}, where the tokens lead the raw recording the most (\Cref{fig:interpretability}), the log power of each contact in the high-gamma band alone recovers part of this lead and its power in five bands most of it, though still below the tokens ($r = 0.62$ against $0.73$, paired bootstrap $p < 0.001$), while a linear ridge predicts the high-gamma power of each contact and patch almost perfectly from its token, and not at all from its raw samples (\Cref{fig:oscillatory_power}).

\FloatBarrier
\subsection{Robustness of the evaluation protocol}
\label{app:protocol_robustness}

The \nb score rests on choices that could be made differently: \textit{Lite} subsets, the scoring of participant labels per recording, the aggregation of tasks, and one adaptation recipe. This section measures how much each choice moves the results.

\begin{figure}[p]
    \centering
    \includegraphics[width=\linewidth]{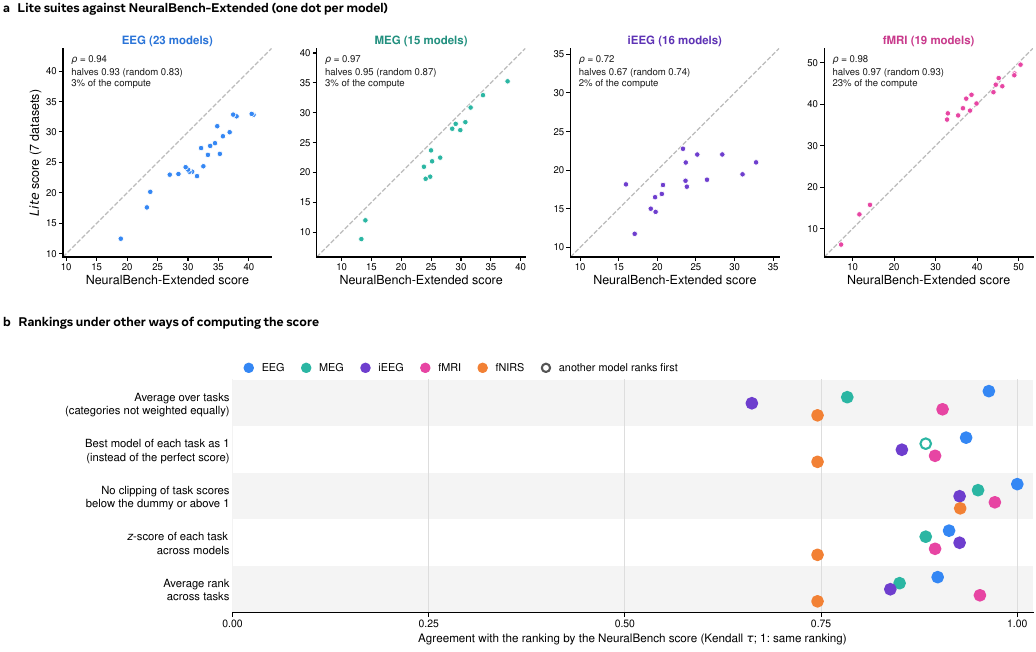}
    \caption{\textbf{Robustness of the evaluation protocol.} \textbf{(a)} Each reference model's score on the \textit{Lite} suite of its benchmark (\Cref{tab:lite_suites}, seven primary datasets; \nbfnirs has none) against its \nbext score on the validated datasets (dashed: equality), with their Spearman $\rho$; halves: the suite scored on the second half of 200 random halves of the reference models, mean $\rho$, against suites of one random primary dataset per category on the same halves (random); the suite's training time as a share of \nbext's (sums of median training runs; \nbfmri: of \nbfmri itself). \textbf{(b)} Kendall $\tau$ between the ranking of every model, \model included, by the \nb score and their ranking under each other aggregation rule, one dot per benchmark; hollow: another model ranks first.}
    \label{fig:protocol}
\end{figure}

\subsubsection{Validation of the \textit{Lite} suites}
\label{app:lite_validation}
The \textit{Lite} suites are selected as described in \Cref{app:lite}, and we validate them on the release results, against the \nbext scores (on fMRI, those of \nbfmri), in two ways.
First, within the reference models, each model's \textit{Lite} score is computed on the suite selected without it, and these scores are compared with the \nbext scores.
Second, we split the reference models into two random halves 200 times and measure on the second half how well a suite's scores rank the models as the \nbext score does (Spearman $\rho$): the suite of \Cref{tab:lite_suites}, a suite selected on the first half, and suites that take one dataset at random in each category.
The suites follow the \nbext score with $\rho$ of 0.94 on \nbeeg, 0.97 on \nbmeg, 0.72 on \nbieeg and 0.98 on \nbfmri on the reference models (\Cref{fig:protocol}a).
Computed on the suite selected without the model, the \textit{Lite} scores follow it with $\rho$ of 0.83, 0.95, 0.86 and 0.96, and on the second halves the suites rank the models with 0.93, 0.95, 0.67 and 0.97, against 0.83, 0.87, 0.74 and 0.93 for suites of one random primary dataset per category.
Selected on the first half, a suite ranks the second with 0.93, 0.94, 0.79 and 0.93, and other criteria (item response theory with one or two factors~\citep{polo2024tinybenchmarks}, Fisher's discriminant ratio, or the correlation of each dataset with its category score or with the global score) agree with the \nbext score less well: 0.84 to 0.91 on \nbeeg, 0.84 to 0.94 on \nbmeg, 0.71 to 0.79 on \nbieeg and 0.90 to 0.93 on \nbfmri.
The selection thus beats random suites on models it was not selected on by 0.10 on \nbeeg, 0.07 on \nbmeg and 0.05 on \nbieeg, and matches them on \nbfmri, where random suites already rank the models well (0.93).
The shipped suites, selected with most of these models, beat random suites on the second halves by 0.10, 0.09 and 0.04 on \nbeeg, \nbmeg and \nbfmri, but not on \nbieeg (0.67 against 0.74).
\nbieeg's \textit{Lite} suite tracks the \nbext ranking less closely ($\rho = 0.72$) than the other suites (0.94 to 0.98): \nbieeg datasets of the same task category rank the models differently (mean rank correlation of 0.20 between them, against 0.50 on \nbeeg and 0.49 on \nbmeg), and its Executive function and States categories offer only two and one primary datasets, which track their category poorly ($\rho$ of 0.48 and 0.45 at best).
The dataset that represents a category is often a close call, as the bootstrap resamples of \Cref{app:lite} select it in 27 to 100\,\% of cases (\Cref{tab:lite_suites}).
A \textit{Lite} score therefore sorts models into tiers, and claims about individual models rest on \nbu and \nbext.
\model, which took no part in the selection, ranks \robbtwoalite.

\subsubsection{Per-recording scoring}
\label{app:splits}
Labels that belong to a participant are scored per recording (\Cref{app:metrics}), and the others (\eg \texttt{age} on \nbeeg) per window, so that a test set of a few participants yields many correlated windows.
Had the \texttt{dementia diagnosis} and \texttt{pathology} tasks of \nbeeg and the \texttt{depression diagnosis} and \texttt{sex} tasks of \nbmeg been scored per window instead, the \nb score would move by 0.5 points on average on both benchmarks and the ranking of the models would barely change (Kendall $\tau$ of 0.98 and 0.96 with the per-recording ranking, same leader), but the order of the models within each of these tasks would change ($\tau$ of 0.46 to 0.86).

\subsubsection{Aggregation}
\label{app:aggregation}
Averaging categories rather than tasks makes the weight of a task depend on the size of its category, from \robweightmin\,\% to \robweightmax\,\% of a device score, and categories in which every model stays close to the dummy predictor weigh without separating models. For example, on \nbfmri, Clinical and Traits carry none of the variance of the score across models (their share is $\robfmrilowshare$\,\%), whereas \robeegtop{} on \nbeeg.
\Cref{fig:protocol}b compares the ranking of every model, \model included, under the \nb score and under five alternatives: the mean over tasks instead of categories, the best model of each task as ceiling instead of the perfect score, no clipping, $z$-scores across models, and the mean rank.
\model ranks first on every benchmark under every rule but one: on \nbmeg, REVE leads when the best model of each task sets the ceiling%
.
Clipping changes little, although \robbelowdummyieeg\,\% of the model--task scores of \nbieeg are below the dummy predictor before it.

\subsubsection{Optimization}
\label{app:optimization}
On \nbeeg (seven models on its \textit{Lite} suite, one seed per setting and three at the default), the shared hyperparameters score on average 1.4 points below each model's best setting on a grid of learning rate, weight decay, batch size and training length (at most 2.6), against a spread of 0.7 points across seeds. Ranking every model at its best setting only swaps LaBraM and CBraMod (Kendall $\tau$ of 0.90 with the default ranking). Tripling the learning rate raises EEGNet and CTNet by 2 to 3 points and doubling the training length by 1.6, so the default budget is slightly short for small task-specific architectures.

\FloatBarrier

\subsubsection{Read-out sensitivity on the fMRI Clinical tasks}
\label{app:clinical_readout}
We compared four read-outs of the same frozen encoders on the three fMRI Clinical tasks. Two are the linear and attentive probes of \nbfmri on 14 to 21~s windows, and two are a linear and an attentive probe over whole recordings (embeddings or tokens averaged over all windows of a run, one sample per recording).
No model leads every read-out, as the four read-outs put three different models first (\Cref{tab:clinical_readout}). Averaged over the four read-outs, the models' scores differ by at most 1.5 points (51.2 to 52.7\,\%), less than the 95\,\% interval of a three-task mean (about $\pm$4 points, with 127 to 213 test participants per task), so the models cannot be told apart on these tasks.
Foundation-model papers that evaluate on these datasets report the same picture with whole scans and random splits. In these papers, models are poorly differentiated and rarely beat a connectivity baseline~\citep{lane2026scaling,gijsen2026brainsemantoks}.

\begin{table}[h]
\centering
\small
\caption{Read-out sensitivity on the fMRI Clinical tasks: balanced accuracy (\%), mean of \texttt{adhd diagnosis}, \texttt{asd diagnosis} and \texttt{dementia diagnosis}, from the same frozen encoders. Windows: the probes of \nbfmri (predictions averaged per recording). Whole recording: embeddings (logistic regression) or tokens (attentive probe) averaged over all windows of a run. Best per column in bold. 95\,\% interval of a three-task mean: about $\pm$4 points.}
\label{tab:clinical_readout}
\begin{tabular}{lccccc}
\toprule
 & \multicolumn{2}{c}{Windows} & \multicolumn{2}{c}{Whole recording} & \\
\cmidrule(lr){2-3}\cmidrule(lr){4-5}
Model & Linear & Attentive & Linear & Attentive & Mean \\
\midrule
CortexMAE-F & \textbf{53.5} & 50.2 & 52.4 & \textbf{54.7} & 52.7 \\
Brain-Semantoks & 52.9 & \textbf{53.6} & 51.6 & 51.8 & 52.5 \\
CortexMAE-V & 52.8 & 49.5 & 52.6 & 51.5 & 51.6 \\
\model & 49.9 & 49.3 & \textbf{54.3} & 51.3 & 51.2 \\
\bottomrule
\end{tabular}
\end{table}
\FloatBarrier

\section{Supplementary Discussion}
\label{app:discussion}

\subsection{Related work}
\label{app:related}

\paragraph{Brain foundation models.}
Brain foundation models are pretrained with contrastive learning~\citep{kostas2021bendr}, masked reconstruction~\citep{caro2023brainlm,wang2023brainbert}, latent prediction~\citep{dong2024brainjepa} or the prediction of discrete codes from a neural tokenizer trained beforehand to reconstruct the signal~\citep{jiang2024labram,xiao2025brainomni,barmpas2025neurorvq}, and recent ones embed each channel with its spatial position to handle heterogeneous sensor layouts~\citep{elouahidi2025reve,xiao2025brainomni,han2025diver}.
Most are pretrained on one device and evaluated on downstream tasks of their own choice. They include BIOT, LaBraM, EEGPT, CBraMod, LUNA and REVE on EEG~\citep{yang2023biot,jiang2024labram,wang2024eegpt,wang2025cbramod,doner2025luna,elouahidi2025reve}, BBL, MEG-XL and MEG-GPT on MEG~\citep{jayalath2025bbl,jayalath2026megxl,huang2026meggpt}, BrainBERT, Brant, PopT and BaRISTA on iEEG~\citep{wang2023brainbert,zhang2023brant,chau2024popt,oganesian2025barista}, BrainLM, SwiFT, Brain-JEPA, BrainMass, NeuroSTORM, fMRI-LM, Omni-fMRI and SLIM-Brain on fMRI~\citep{caro2023brainlm,kim2023swift,dong2024brainjepa,yang2024brainmass,wang2025neurostorm,wei2025fmrilm,wang2026omni,wang2025slim}, and GeoNIRS and MtReNIRS on fNIRS~\citep{li2026geonirs,chae2026mtrenirs}.

\paragraph{Multi-device models.}
A few foundation models are pretrained on two or three devices. BrainOmni~\citep{xiao2025brainomni} covers EEG and MEG, with a tokenizer that encodes the position, orientation and type of each sensor. BrainWave~\citep{yuan2024brainwave}, FoME~\citep{shi2024fome}, EpiNT~\citep{zhang2025epint}, DIVER-1~\citep{han2025diver} and SPOTR~\citep{gui2026spotr} (with ECG and PPG) cover scalp and intracranial EEG, while MCSP~\citep{wei2025mcsp} is pretrained on EEG and fMRI and iBrain~\citep{chen2026ibrain} on iEEG and intracortical spikes. Brain-OF~\citep{guo2026brainof} covers fMRI, EEG and MEG, with a sampler that projects the three devices into one space and a mixture of shared and modality-specific experts.
Brain Harmony (BrainHarmonix)~\citep{dong2025brainharmony} combines structural and functional MRI.
Other multi-device models align brain activity with the representations of pretrained AI models. NeuroBind~\citep{yang2024neurobind} aligns EEG, fMRI, calcium imaging and spikes with image and text embeddings, and \citet{ferrante2024towards} align EEG, MEG and fMRI with them. BrainFLORA~\citep{li2025brainflora} and NOBEL~\citep{tang2026nobel} align EEG, MEG and fMRI with large language models, as \citet{ye2025decoding} do for fMRI, then EEG and MEG, and NeuroLM~\citep{jiang2025neurolm} for EEG alone.
Like LaBraM, BrainOmni and NeuroRVQ, \model predicts the discrete codes of masked patches, but without a tokenizer network: its residual quantizer is fitted online, by $k$-means, on the $z$-scored patches themselves and then frozen, so pretraining has a single stage. With patches embedded by their 3D sensor positions, it extends this objective to every device, with one encoder, objective and set of hyperparameters.

\paragraph{EEG benchmarks.}
Beyond competitions on brain--computer interfaces (BCIs) and transfer learning~\citep{Tangermann_2012,wei20222021} and the MOABB library~\citep{jayaram2018moabb, moabb2025}, benchmarks of EEG foundation models target clinical diagnosis (EEG-Bench, 14 datasets~\citep{kastrati2025eeg}), BCIs (AdaBrain-Bench~\citep{wu2025adabrain}, and comparisons with traditional decoders~\citep{lee2025capable,yang2026steegformer}), both, with clinical metrics (NeuroAtlas, 42 datasets~\citep{kontras2026neuroatlas}), or many paradigms at once. This last group includes EEG-FM-Bench~\citep{xiong2025eeg}, OmniEEG-Bench with 54 datasets~\citep{lu2026omnieegbench}, EEG-Arena with 30 foundation models on 23 datasets~\citep{chen2026eegarena} and the first version of \nb with 36 tasks~\citep{banville2026neuralbench}.
These benchmarks reach different conclusions. On EEG-Arena, EEG foundation models outperform supervised baselines on most tasks, whereas on NeuroAtlas they do not consistently outperform generic time-series foundation models, and controlled comparisons find that they gain little over task-specific architectures, random initialization or band-power features~\citep{lee2025capable,jeon2026controlled}.

\paragraph{Benchmarks for the other devices.}
For MEG, LibriBrain and its competition standardize speech detection and phoneme classification on over 50 hours of one participant~\citep{ozdogan2025libribrain,landau2025pnpl}.
For iEEG, Neuroprobe decodes auditory, visual and linguistic features of movies from 10 intracranial participants~\citep{zahorodnii2025neuroprobe} and iMINDBench defines 15 decoding tasks on three movie-watching datasets from several institutions~\citep{chau2026imindbench}, while Omni-iEEG targets epilepsy, with clinical tasks on 302 patients~\citep{duan2026omni}.
For fMRI, BrainHub~\citep{xia2024umbrae} evaluates the captioning, grounding, retrieval and visual decoding of seen images and NSD-Imagery~\citep{kneeland2025nsdimagery} the reconstruction of imagined ones, both built on the Natural Scenes Dataset. The Algonauts challenges evaluate the prediction of brain responses to short videos, natural images and movies~\citep{cichy2021algonauts,gifford2023algonauts,gifford2024algonauts}. fMRI foundation models, in contrast, are not evaluated on a common benchmark. Each is evaluated in its own paper on datasets of its choosing, from 2 for BrainLM to 12 for NeuroSTORM (\Cref{fig:data}b).
For fNIRS, BenchNIRS~\citep{benerradi2023benchmarking} compares six classical and deep models on five tasks from four datasets, a mental-workload benchmark~\citep{huang2021tufts} covers 68 participants, and fNIRSAtlas~\citep{makela2026fnirsatlas} defines 23 tasks on 19 data collections (375 participants), none of them with foundation models. GeoNIRS and MtReNIRS are evaluated on 8 and 3 held-out datasets of their own choice~\citep{li2026geonirs,chae2026mtrenirs}, and 67 public datasets have been curated for pretraining~\citep{possomurillo2026towards}.
Benchmarks of neural population models use intracortical recordings, mostly from animals~\citep{pei2021neural,karpowicz2024few,andre2026brainwidebench}.

\paragraph{Multi-device evaluation and \nbu.}
Brain4FMs~\citep{shen2026brain4fms} is the only other benchmark we found that covers more than one device, with 17 models evaluated on 21 EEG and iEEG datasets.
Multi-device models are otherwise evaluated in their own papers, on 7 to 15 datasets in all for BrainOmni, Brain-OF and BrainWave, with one to eight tasks per device (\Cref{fig:data}b).
\nbu differs in three ways.
First, it covers \devicelistreport, with \ntasksunique tasks on \nbdatasets datasets, and \Cref{fig:data}b compares its tasks and recording hours with those of most of the benchmarks and model papers above.
Second, it evaluates every model with one protocol. Each task has one split and one metric for every model, and every pretrained encoder is read by the same attentive probe and adapted with the same strategy and hyperparameters, so that handcrafted features, task-specific architectures and single- and multi-device foundation models are compared on equal terms. Each foundation model is also run on every device its input layer accepts, for instance BrainOmni and Brain-OF on each of their devices, DIVER-1 on iEEG and EEG, and REVE, pretrained on EEG only, also on MEG (\Cref{app:baselines}).
Third, the \nb score of each device normalizes every task score between a dummy predictor and a perfect score and balances task categories, so that all the models of a device are compared on one absolute scale, but it is not compared across devices, whose tasks differ.
\nbu is, to our knowledge, the first benchmark to evaluate models on \devicelistreport under a single protocol.

\subsection{Limitations of the evaluation protocol}
\label{app:protocol_limitations}
Four limitations of the protocol of \Cref{sec:framework} bear on how the scores are read.

\paragraph{Shortcuts.}
The 0 of the score is the dummy predictor (\Cref{app:score}).
On some tasks, a model can score above it without decoding the intended process, by exploiting a known shortcut that needs no brain data like the acquisition site on the fMRI Clinical tasks (\Cref{app:site_control}), the order of the classes in the recordings of several \nbeeg \texttt{motor imagery} datasets, and word length and frequency on the \texttt{word} tasks.
On these tasks, a score is therefore an upper bound on how much of the intended process a model decodes.

\paragraph{Pretraining overlap.}
\label{app:overlap}
\model's own pretraining corpus overlaps with the benchmark because it holds the recordings of \robbtwoaseen, with the test data of every task held out (\Cref{sec:model}).
As for the other models, its bars are hatched on these datasets in the per-task results (\Cref{app:per_task}).

\paragraph{Shared read-outs on \nbmeg.}
On \nbmeg, the shared read-outs pool tokens across channels, which caps models whose tokens are per-channel streams: with frozen features on one MEGIN dataset (four classes, chance 25\,\%), MEG-XL reaches 24\,\% balanced accuracy with the mean over channels and time against 70\,\% with its authors' read-out, which keeps the channels, and MEG-GPT 37\,\% with the attentive probe against 50\,\% with its paper's read-out and 80\,\% with a head that keeps its 52 parcel streams. We keep the shared read-outs for comparability; for these models they are a limit of the protocol.

\paragraph{Clinical diagnosis from fMRI.}
The site control (\Cref{app:site_control}) and the sensitivity of the scores to the read-out (\Cref{app:clinical_readout}) suggest that ranking models on clinical diagnosis from fMRI calls for a dedicated benchmark. It would pool larger test cohorts across studies, repeat the splits by participant while keeping the site control, fix one whole-recording read-out for all models and control for confounds beyond the site, such as head motion, age and sex.
We leave such a benchmark to future work. For comparability across devices, \nbfmri evaluates its Clinical tasks on short windows, like all its other tasks.

\end{document}